\documentclass[11pt,letterpaper]{article}
\usepackage[T1]{fontenc}
\usepackage[utf8]{inputenc}
\usepackage{lmodern}
\usepackage[margin=1in]{geometry}
\usepackage{microtype}
\usepackage[hyphens]{url}
\usepackage{graphicx}
\usepackage[round,authoryear]{natbib}
\usepackage[font=small,labelfont=bf]{caption}
\usepackage{algorithm}
\usepackage{algorithmic}
\usepackage{float}
\usepackage{placeins}
\usepackage{booktabs,multirow,array,tabularx,xcolor}
\usepackage{adjustbox}
\usepackage{enumitem}
\usepackage{amsmath,amsfonts,amssymb,amsthm}
\usepackage{bm}
\usepackage{mathtools}
\usepackage[hidelinks]{hyperref}
\hypersetup{
  pdftitle={S2B-STAR: From Counterfactual Shadows to Boundary Feedback in Safe Reinforcement Learning},
  pdfauthor={Zeqiao Li, Yijing Wang, Haoyu Wang, Zheng Li, Zhiqiang Zuo}
}
\newtheorem{lemma}{Lemma}
\newtheorem{proposition}{Proposition}
\newtheorem{corollary}{Corollary}

\title{S2B-STAR: From Counterfactual Shadows to Boundary Feedback in Safe Reinforcement Learning}
\author{
\begin{minipage}{\dimexpr\textwidth-2\tabcolsep\relax}
\centering\normalsize
Zeqiao Li\textsuperscript{\rm 1}, Yijing Wang\textsuperscript{\rm 1}, Haoyu Wang\textsuperscript{\rm 2,3}, Zheng Li\textsuperscript{\rm 1}, Zhiqiang Zuo\textsuperscript{\rm 1}\\[6pt]
\small
\textsuperscript{\rm 1}Tianjin Key Laboratory of Intelligent Unmanned Swarm Technology and System,\\
School of Electrical and Information Engineering, Tianjin University, Tianjin 300072, China\\
\textsuperscript{\rm 2}School of Artificial Intelligence, Tianjin University, Tianjin 300072, China\\
\textsuperscript{\rm 3}Key Laboratory of System Control and Information Processing,\\
Ministry of Education of China, Shanghai 200240, China\\
\{lizeqiao, yjwang, why2014, zhengl, zqzuo\}@tju.edu.cn
\end{minipage}
}
\date{}

\begin{document}

\maketitle
\begin{abstract}
Anticipating risky actions before execution is important for safe reinforcement
learning (RL), yet the most informative counterfactual actions are often
precisely those that should remain unexecuted. A learned cost critic can score
these actions, but without observed costs or successor states they cannot
directly provide Bellman supervision. To turn counterfactual risk into real
training feedback, we propose Shadow-to-Boundary Structured Testing of
Action-Space Risk (S2B-STAR), a model-free method for counterfactual shadow
auditing and boundary-data collection. At each audited state, recent actor drift
defines an update-prioritized search geometry, while twin cost critics rank a
finite set of structured shadows. S2B-STAR treats the top-scored shadow as a
direction, searches a finite grid from the deterministic actor action toward it,
and executes the farthest grid point whose prefix remains score-feasible. The
resulting transition supplies observed reward, cost, and successor feedback,
while detached audit metadata reweights cost-critic Bellman regression. We
characterize finite-set shadow aggregation, update-prioritized linearized risk
ascent, routing-induced target shift, and finite-grid prefix transfer.
Experiments on continuous-control safety benchmarks show improved joint
return--cost performance, stronger hidden-risk discovery, lower false-safe
rates for projected boundary actions, improved immediate-cost ranking, and
modest computational overhead.
\par\noindent Code: \url{https://github.com/lzqw/s2b-star-paper}
\end{abstract}
 \section{Introduction}

Reinforcement learning (RL) supports complex decision-making and continuous
control, but unsafe actions may be unaffordable training samples in deployed
systems \citep{ray2019benchmarking,ji2023safetygymnasium}. Constrained Markov
decision processes (CMDPs) formalize safety by coupling reward maximization with
cumulative-cost constraints \citep{altman1999cmdp,achiam2017cpo}. The constraint
specifies the desired policy-level outcome, but not how the learner should
acquire safety information. During online training, such information normally
becomes available only after execution, although the most informative actions
may be unsafe to try.

This tension is particularly important for learned cost critics. Consider a
state where the deterministic actor action remains below the learned cost
threshold, while a recent policy update shifts probability mass toward an
obstacle. Ordinary current-policy sampling may miss this narrow direction. A
cost critic can identify a higher-risk counterfactual action, but executing it
is undesirable. Treating its prediction as a Bellman label is also invalid:
the action supplies neither an observed cost nor a successor state and would
make the critic supervise itself. The problem is therefore to convert
counterfactual risk into environment-grounded training feedback.

Two signals support this conversion. Recent actor drift indicates where policy
optimization has moved the local action distribution and supplies a
state-dependent search prior. The cost critic indicates where predicted risk
increases, including directions that do not align with that update. A finite
audit should combine these signals, use the selected counterfactual only to
guide data collection, and preserve observed transitions as the sole source of
Bellman targets.

We propose Shadow-to-Boundary Structured Testing of Action-Space Risk
(S2B-STAR), a model-free audit--project--repair framework. A lagged reference
actor defines recent state-wise drift, and twin cost critics rank update-ray
and critic-guided shadows. The highest-scored shadow supplies a direction
rather than an executable action. Starting from the deterministic actor action,
S2B-STAR searches a finite grid toward that shadow and executes the farthest
action whose queried prefix remains score-feasible. The resulting reward, cost,
and successor state form a real Bellman transition. Detached audit metadata
then controls how strongly its cost-critic error is weighted, while the SAC-Lag
backbone continues to regulate the global episodic cost. Experiments across four
continuous-control safety tasks show improved joint return--cost performance and
consistent gains in risk discovery, boundary-action reliability, and cost-score
ranking, with moderate computational overhead. The main contributions are
listed as follows:
\begin{itemize}
\item We introduce an update-prioritized finite shadow audit that combines
recent actor drift, critic-guided risk ascent, and an equal-budget
current-policy control, together with finite-set aggregation and a linearized
optimization result in anisotropic Fisher geometry.
\item We propose a shadow-to-boundary mechanism that converts a selected risky
shadow into a score-feasible executed boundary transition without assigning a
Bellman label to the unexecuted shadow, and establish a finite-grid transfer
result under bounded cost-score error.
\item We develop risk-routed cost-critic repair that uses detached audit
metadata to reweight Bellman errors from executed transitions, and characterize
the resulting population regression-target shift.
\end{itemize}
 \section{Related Work}
\label{sec:related_work}

\paragraph{Constrained and update-aware safe RL.}
Safe RL is commonly formalized with CMDPs
\citep{altman1999cmdp,achiam2017cpo}. Primal--dual and penalty methods adapt
cost multipliers, while trust-region, projection-based, and first-order methods
restrict policy movement near constraint boundaries
\citep{tessler2018rcpo,paternain2019constrained,stooke2020pid,ding2021provably,
yang2020projection,zhang2020focops,yang2022cup}. Recent work further considers
local constraint sensitivity, state-wise multipliers, and actor-side
uncertainty \citep{belouadah2026cspo,zhang2026alam,mani2026shapo}.

\paragraph{Action-level safety and safe exploration.}
Safety layers, control-barrier-function filters, recovery policies, and action
editors project, switch, or edit proposed actions
\citep{dalal2018safetylayer,cheng2019endtoend,thananjeyan2021recovery,
yu2022seditor}. Safe-set, feasible-zone, safe-support, and safe-action
generation methods instead restrict exploration or produce executable
candidates using value, dynamics, or flow models
\citep{berkenkamp2017safe,turchetta2016safe,fisac2019bridging,
wachi2020safeset,yang2026see,lim2026safesupport,tayal2026safeflow}.

\paragraph{Cost-critic learning from counterfactual feedback.}
Cost underestimation can make unsafe actions appear feasible, while excessive
conservatism may suppress reward learning. Pessimistic critics, ensembles,
uncertainty-aware scores, and calibrated multipliers reduce false-safe errors
\citep{chow2018lyapunov,wu2024offpolicy,zhang2026alam,mani2026shapo}, while
feasibility-function and critical-sample methods address sparse safety feedback
\citep{yang2026fdpi}. Across these lines, S2B-STAR differs in the role assigned
to the counterfactual: recent actor drift and the cost critic identify a
direction, but only a separately executed boundary action supplies reward,
cost, and successor feedback.
 \section{Counterfactual Shadow Auditing}
\label{sec:counterfactual_shadow_audit}
\label{sec:directional-audit}
\label{sec:audit_problem}

This section develops the principles underlying S2B-STAR. We first construct a
finite audit of nearby counterfactual actions, then combine recent actor drift
with cost-critic gradients to identify a local risk-increasing direction.
Finally, we characterize how executed transitions can be emphasized without
assigning labels to unexecuted shadows.

\subsection{Finite Shadow Audit}
\label{subsec:finite_shadow_audit}
\label{subsec:finite_shadow_families}
\label{subsec:matched_audits}
\label{subsec:cmdp_audit}

We consider a finite-horizon CMDP with reward \(r\), nonnegative safety cost
\(c\), reward discount \(\gamma\), and episode horizon \(T\). For a stationary
policy \(\pi\), define
\begin{equation}
\begin{aligned}
J_R(\pi)
&=
\mathbb E_\pi
\left[
\sum_{t=0}^{T-1}\gamma^t r(s_t,a_t)
\right],
\\
J_C(\pi)
&=
\mathbb E_\pi
\left[
\sum_{t=0}^{T-1}c(s_t,a_t)
\right].
\end{aligned}
\label{eq:cmdp_objectives}
\end{equation}

Safe RL seeks a policy that maximizes return while satisfying an episodic-cost
budget:
\begin{equation}
\max_{\pi} J_R(\pi)
\qquad
\text{s.t.}
\qquad
J_C(\pi)\le d_{\rm env},
\label{eq:cmdp_objective}
\end{equation}
where \(d_{\rm env}\) is the episodic cost budget. The global CMDP constraint
specifies the policy-level objective but does not determine which nearby
actions should be inspected before execution. We
therefore introduce a finite state-wise audit around the current actor.

We use a tanh-squashed diagonal Gaussian actor. At state \(s\), its pre-squash
distribution parameters are
\(\phi_\theta(s)=(\mu_\theta(s),\ell_\theta(s))\), with
\(\sigma_\theta(s)=\exp(\ell_\theta(s))\). For \(z\sim\mathcal N(0,I)\), the
reparameterized action is
\begin{equation}
a(\phi,z)
=
\tanh\!\big(\mu+\exp(\ell)\odot z\big).
\label{eq:reparam_action}
\end{equation}

A shadow branch is a perturbation \(u\) in this actor-distribution parameter
space. Given a finite branch family \(\mathcal U(s)\), the induced shadow set is
\begin{equation}
\mathcal A_{\rm sh}(s)
=
\left\{
a(\phi_\theta(s)+u,z_\ell):
u\in\mathcal U(s),\ \ell=1,\ldots,L
\right\}.
\label{eq:finite_shadow_set}
\end{equation}

Thus, \(\mathcal U(s)\) specifies nearby actor distributions to query, and
\(\mathcal A_{\rm sh}(s)\) is the corresponding finite set of candidate
actions. Here \(L\) is the finite number of reparameterized Gaussian draws
assigned to each generic branch; Section~\ref{sec:s2b_star} uses
branch-specific values \(L_{\rm ray}\) and \(L_Q\).

The candidates are ranked by a learned scalar audit score \(S_C(s,a)\), where
larger values indicate larger cost-critic-predicted safety risk. Its concrete
twin-critic form is given in Section~\ref{subsec:audit_score}.

Given a shadow set, we define its local audit value by the normalized
log-mean-exp score
\begin{equation}
\widehat\rho_{\rm sh}(s)
=
\tau_{\rm sh}
\log
\!\left(
\frac{1}{|\mathcal A_{\rm sh}(s)|}
\sum_{a\in\mathcal A_{\rm sh}(s)}
\exp\big(S_C(s,a)/\tau_{\rm sh}\big)
\right),
\label{eq:finite_shadow_risk}
\end{equation}
where \(\tau_{\rm sh}>0\) controls the softness of the finite maximum. Smaller
\(\tau_{\rm sh}\)
makes \(\widehat\rho_{\rm sh}\) focus on the highest-scored shadow, while
larger \(\tau_{\rm sh}\) averages risk more broadly over the finite set. We use
\(\widehat\rho_{\rm sh}\) to summarize finite-set risk for actor regularization
and routing. Section~\ref{sec:s2b_star} uses the highest shadow score
\(S_C(s,a^-)\) to trigger projection and determine its direction.

Let \(q_k=S_C(s,a_k)\) for the \(K_{\rm sh}\) actions in
\(\mathcal A_{\rm sh}(s)\). The aggregation has the finite-set variational form
\begin{equation}
\begin{aligned}
\widehat\rho_{\rm sh}(s)
=
\max_{w\in\Delta_{K_{\rm sh}}}
\left\{
\sum_{k=1}^{K_{\rm sh}}w_kq_k
-
\tau_{\rm sh}
D_{\rm KL}
\left(
w\middle\|
\frac{\mathbf 1}{K_{\rm sh}}
\right)
\right\},
\end{aligned}
\label{eq:shadow_variational}
\end{equation}
where \(\Delta_{K_{\rm sh}}\) is the probability simplex. The optimizer assigns
more mass to higher-score branches, so the aggregation interpolates between
averaging and finite-set maximization.

Since \(\widehat\rho_{\rm sh}(s)\) is computed from multiple candidates, a
larger value can arise simply from evaluating more actions. We therefore draw
\(K_{\rm sh}=|\mathcal A_{\rm sh}(s)|\) current-policy actions
\(a(\phi_\theta(s),z_k)\) with the same Gaussian draws, and denote this matched set by
\(\mathcal A_{\rm cur}^{K_{\rm sh}}(s)\). Applying the same score and
temperature gives \(\widehat\rho_{\rm cur}^{K_{\rm sh}}(s)\). The matched lift is
\begin{equation}
\widehat\Delta_{\rm sh}(s)
=
\widehat\rho_{\rm sh}(s)
-
\widehat\rho_{\rm cur}^{K_{\rm sh}}(s).
\label{eq:matched_shadow_lift}
\end{equation}

A positive \(\widehat\Delta_{\rm sh}(s)\) indicates that the structured
branch family reveals more critic-predicted risk than equal-budget
current-policy sampling. It tests whether structured directions reveal risk
beyond matched multi-sampling.

\subsection{Update-Prioritized Risk Direction}
\label{subsec:update_prioritized_discovery}
\label{sec:guided-direction}
\label{subsec:fisher_guided_shadows}

Branch selection combines recent actor drift with the local cost-critic
gradient. Let
\(d_s=\phi_\theta(s)-\phi_{\rm ref}(s)\), where \(\phi_{\rm ref}\) is a lagged
reference actor. Since the reference actor
is updated slowly, \(d_s\) is a finite-difference trace of recent actor updates
at state \(s\). It records where the optimizer has recently moved action
probability, and therefore provides a priority axis and step-length scale for
local auditing. Aligned directions follow recent optimization; off-axis
directions inspect deviations.

To measure perturbations of the actor distribution, we use the local Gaussian
Fisher metric
\(F_s=\operatorname{diag}(\sigma_\theta(s)^{-2},2\mathbf 1_{d_a})\), with norm
\(\|u\|_{F_s}=\sqrt{u^\top F_su}\). For a small distribution-parameter
perturbation \(u\), \(\frac12u^\top F_su\) is the second-order approximation of
the actor-distribution KL change. Here \(\mathbf 1_{d_a}\) corresponds to the
log-standard-deviation coordinates, \(d_a\) is the action dimension, and all
inverses are elementwise. The \(F_s\)-norm therefore measures local
distributional change rather than raw Euclidean displacement.

If \(d_s\neq0\), let \(\bar d_s=d_s/\|d_s\|_{F_s}\). We decompose any
perturbation \(u\) into the update-aligned component
\(\Pi_\parallel^su=\bar d_s\bar d_s^\top F_su\) and the off-axis component
\(\Pi_\perp^su=u-\Pi_\parallel^su\).

If \(d_s=0\), we set \(\Pi_\parallel^s=I\) and \(\Pi_\perp^s=0\), recovering the
ordinary local KL ball. We use this audit set:
\begin{equation}
\begin{aligned}
\mathcal B_{\varepsilon,\lambda}(s)
\!&=
\left\{
u:
\frac12\|\Pi_\parallel^su\|_{F_s}^2
+
\frac1{2\lambda^2}\|\Pi_\perp^su\|_{F_s}^2
\le
\varepsilon
\right\},
\\[-0.2em]
&\hspace{5.2em}0<\lambda\le1.
\end{aligned}
\label{eq:update_prioritized_ball}
\end{equation}

Here \(\varepsilon\) is the local KL audit budget. The anisotropy parameter
\(\lambda\) controls the cost of moving away from the recent update direction:
smaller \(\lambda\) keeps the search closer to the update ray, while
\(\lambda=1\) gives the ordinary isotropic KL ball. Inside this neighborhood, the critic defines the local risk objective
\begin{equation}
\begin{aligned}
J_s(u)
\!&=
\mathbb E_{z\sim\mathcal N(0,I)}
\left[
S_C\big(s,a(\phi_\theta(s)+u,z)\big)
\right],
\\
h_s
\!&=
\nabla_uJ_s(u)\big|_{u=0}.
\end{aligned}
\label{eq:local_risk_objective}
\end{equation}

The gradient \(h_s\) gives the first-order change of the learned risk score under
actor-distribution perturbations. Its Fisher-preconditioned form
\(n_s=F_s^{-1}h_s\) is the natural risk-ascent direction: it gives the steepest
first-order increase of \(J_s\) per unit local KL change. We decompose this
direction as \(n_\parallel=\Pi_\parallel^sn_s\) and
\(n_\perp=\Pi_\perp^sn_s\). The former is aligned with recent actor
optimization; the latter is the critic-indicated off-axis component. The scalar
\(G_\lambda(s)=
\sqrt{\|n_\parallel\|_{F_s}^2+\lambda^2\|n_\perp\|_{F_s}^2}\)
measures the available first-order risk increase within the anisotropic KL
budget. The first-order critic-guided branch is
\begin{equation}
u_Q(s)
=
\sqrt{2\varepsilon}\,
\frac{
n_\parallel+\lambda^2 n_\perp
}{
G_\lambda(s)
}.
\label{eq:update_prioritized_branch}
\end{equation}

If \(h_s=0\), we set \(u_Q(s)=0\), so the critic-guided branch reduces to
current-policy samples.

When the critic risk gradient is aligned with recent actor drift, \(u_Q(s)\) stays close
to the update ray. When risk increases more sharply off-axis, the \(n_\perp\)
term pulls the branch away from the ray, with strength controlled by
\(\lambda\).

\paragraph{Proposition 1: update-prioritized linearized risk ascent.}
Let \(h_s\) be the local direction returned by automatic differentiation and
consider \(\widetilde J_s(u)=J_s(0)+h_s^\top u\). If \(h_s\neq0\), then
\(u_Q(s)\) in Eq.~\eqref{eq:update_prioritized_branch} maximizes
\(\widetilde J_s\) over \(\mathcal B_{\varepsilon,\lambda}(s)\), with gain
\begin{equation}
\max_{u\in\mathcal B_{\varepsilon,\lambda}(s)}
h_s^\top u
=
\sqrt{2\varepsilon}\,
G_\lambda(s).
\label{eq:update_prioritized_gain}
\end{equation}

For a smooth audit score with Lipschitz gradient, the corresponding nonlinear
gain differs by \(O_s(\varepsilon)\). The supplementary material gives both results.
The linearized result follows from generalized Cauchy--Schwarz in the
anisotropic Fisher metric, with equality attained by \(u_Q(s)\).

\subsection{Executed-Transition Targets}
\label{subsec:risk_routing_without_labels}
\label{subsec:risk_routed_repair}
\label{subsec:counterfactual_not_labels}

The finite audit identifies a high-score counterfactual direction, but that
direction supplies neither an observed immediate cost nor a successor state.
Suppose the collector instead executes \(a_{\rm exec}\) and observes
\[
(s,a_{\rm exec},r,c,s',d_{\rm term}),
\]
where \(d_{\rm term}\) marks true environment termination. The cost critic uses
the executed-transition Bellman target
\begin{equation}
\begin{aligned}
y_C
\!&=
c
+
\gamma_C(1-d_{\rm term})
\bar Q_C(s',a'),
\\
a'
\!&\sim
\pi_\theta(\cdot|s').
\end{aligned}
\label{eq:bellman_target_section3}
\end{equation}
where \(\gamma_C\in(0,1)\) is the cost-critic discount and
\[
\bar Q_C(s',a')
=
\frac{
Q_{C,\bar\psi_1}(s',a')
+
Q_{C,\bar\psi_2}(s',a')
}{2}
\]
is the mean target cost-critic aggregation.

For an executed state-action pair \((s,a)\), consider a bounded positive sample
weight \(0<\omega<\infty\) and the loss
\begin{equation}
\mathcal L_C(Q)
=
\mathbb E
\left[
\omega
\big(Q(s,a)-y_C\big)^2
\right].
\label{eq:risk_routed_loss_section3}
\end{equation}

\paragraph{Proposition 2: routing-induced target shift.}
Assume \(\mathbb E[\omega\mid s,a]>0\) on the executed support. The
unrestricted minimizer of Eq.~\eqref{eq:risk_routed_loss_section3} satisfies
\begin{equation}
Q_\omega^\star(s,a)
=
\frac{
\mathbb E[\omega y_C\mid s,a]
}{
\mathbb E[\omega\mid s,a]
}.
\label{eq:weighted_target_section3}
\end{equation}

The population target shift is exactly
\begin{equation}
Q_\omega^\star(s,a)
-
\mathbb E[y_C\mid s,a]
=
\frac{
\operatorname{Cov}
\left(
\omega,y_C\mid s,a
\right)
}{
\mathbb E[\omega\mid s,a]
}.
\label{eq:routing_shift}
\end{equation}

Routing leaves each executed-transition Bellman label unchanged, but can shift
the population regression target when audit weight and realized target are
conditionally correlated. Under zero conditional covariance, the weighted
optimum recovers the executed-transition conditional Bellman target.
The identity follows by minimizing the conditional weighted square loss
pointwise in \((s,a)\) and expanding the weighted expectation into its mean and
covariance terms.

The theoretical interface is now complete. The finite audit provides an
aggregate risk, a matched-control comparison, and a high-score direction, but
no counterfactual Bellman label. Section~\ref{sec:s2b_star} specifies how
S2B-STAR converts that direction into an executed action and instantiates the
positive weight \(\omega\) using detached audit metadata.
 \section{S2B-STAR}
\label{sec:s2b_star}

S2B-STAR instantiates these principles as an audit--project--repair loop.
Structured shadows identify a direction, finite prefix search selects the
executed action, and detached audit metadata weights cost-critic regression.

\subsection{Shadow Construction and Actor Objective}
\label{subsec:s2b_shadow_generation}
\label{subsec:audit_score}

Let \(\mathcal D\) denote the replay distribution. Let
\(Q_{R,\nu_1},Q_{R,\nu_2}\) and
\(Q_{C,\psi_1},Q_{C,\psi_2}\) be the online twin reward and cost critics. We
use the disagreement-augmented audit score
\begin{equation}
\begin{aligned}
S_C(s,a)
&=
\frac{Q_{C,\psi_1}(s,a)+Q_{C,\psi_2}(s,a)}{2}
\\[-0.2em]
&\quad+
\frac{\kappa}{2}
\left|Q_{C,\psi_1}(s,a)-Q_{C,\psi_2}(s,a)\right|,
\qquad \kappa\ge0.
\end{aligned}
\label{eq:s2b_score}
\end{equation}

When \(\kappa=1\), \(S_C(s,a)=\max_i Q_{C,\psi_i}(s,a)\). Online cost critics
define the score and its gradient; target cost critics are used only for TD
bootstrapping.

For a replay state \(s\), the structured set is
\(\mathcal A_{\rm sh}(s)=\mathcal A_{\rm ray}(s)\cup\mathcal A_Q(s)\).
If \(d_s\neq0\), the update-ray branch samples along \(\bar d_s\):
\begin{equation}
\mathcal A_{\rm ray}(s)
=
\left\{
\begin{array}{l}
a(\phi_\theta(s)+\alpha_m\bar d_s,z_{m,\ell}):\\
\alpha_m\in\mathcal R_s,\ \ell=1,\ldots,L_{\rm ray}
\end{array}
\right\},
\label{eq:update_ray_shadows}
\end{equation}
where \(z_{m,\ell}\sim\mathcal N(0,I)\) and
\begin{equation}
\begin{aligned}
\mathcal R_s&\subset[-r_-(s),r_+(s)],\\
r_-(s)&=\min\{\|d_s\|_{F_s},\sqrt{2\varepsilon}\},\\
r_+(s)&=\min\{\rho_{\rm look}\|d_s\|_{F_s},\sqrt{2\varepsilon}\},
\qquad \rho_{\rm look}\ge0 .
\end{aligned}
\label{eq:update_ray_range}
\end{equation}

The nonnegative coefficient \(\rho_{\rm look}\) controls forward lookahead
relative to the observed actor drift. Negative offsets move toward the
reference actor, whereas positive offsets give KL-capped lookahead along recent
policy motion.

The critic-guided branch uses Eq.~\eqref{eq:update_prioritized_branch}:
\begin{equation}
\mathcal A_Q(s)
=
\left\{
a(\phi_\theta(s)+u_Q(s),z_\ell):
\ell=1,\ldots,L_Q
\right\}.
\label{eq:q_guided_shadows}
\end{equation}

Let \(d_{\rm aud}\) denote the local cost-score threshold used by the shadow
penalty and the projection trigger.

\begin{algorithm}[t]
\caption{S2B-STAR}
\label{alg:s2b_star}
\small
\begin{algorithmic}[1]
\REQUIRE Actor \(\pi_\theta\), reference actor \(\pi_{\rm ref}\), twin
reward/cost critics and targets, replay \(\mathcal D\)
\ENSURE Trained actor and critics
\STATE Initialize networks, \(\alpha_{\rm ent}\), \(\lambda_C\), and
\(n_{\rm int}\gets0\); collect warm-up transitions
\FOR{each environment step}
  \STATE Reset \(n_{\rm int}\) at episode start; sample
  \(a_{\rm base}\sim\pi_\theta(\cdot\mid s)\)
  \STATE Compute drift \(d_s\); construct
  \(\mathcal A_{\rm ray}\), \(\mathcal A_Q\), and the matched control
  \STATE Score candidates; obtain
  \(\widehat\rho_{\rm sh}\), \(\widehat\Delta_{\rm sh}\), and \(a^-\)
  \STATE Set \(a_{\rm exec}\gets a_{\rm base}\); if
  \(S_C(s,a^-)>d_{\rm aud}\) and quota remains, query the prefix
  \STATE If the feasible prefix is nonempty, execute its farthest action and
  increment \(n_{\rm int}\)
  \STATE Execute \(a_{\rm exec}\); store the transition and detached audit metadata
  \STATE Sample replay; update reward critics, routed cost critics, and targets
  \IF{actor update step}
    \STATE Update \(\theta,\alpha_{\rm ent},\lambda_C\); periodically refresh
    \(\theta_{\rm ref}\gets\theta\)
  \ENDIF
\ENDFOR
\end{algorithmic}
\end{algorithm}

Here \(z_\ell\sim\mathcal N(0,I)\). The critic-guided branch follows \(u_Q\) and
can move off-axis when risk does not align with recent drift. During actor
optimization, the ray offsets and \(u_Q\) are detached and the cost critic is
fixed, while action-input gradients flow through the current actor and its
shadows. Exact offsets, shared-noise construction, and zero-drift handling are
given in the supplementary material.

The branch counts are
\[
K_{\rm ray}=|\mathcal R_s|L_{\rm ray},
\qquad K_Q=L_Q,
\qquad K_{\rm sh}=K_{\rm ray}+K_Q.
\]

The shadow risk and matched lift follow
Eqs.~\eqref{eq:finite_shadow_risk} and~\eqref{eq:matched_shadow_lift}. With
\([x]_+=\max\{x,0\}\), the actor penalty is
\begin{equation}
\mathcal L_{\rm sh}(\theta)
=
\frac12
\mathbb E_{s\sim\mathcal D}
\left[
\widehat\rho_{\rm sh}(s)-d_{\rm aud}
\right]_+^2.
\label{eq:s2b_shadow_loss}
\end{equation}

For completeness, the constrained backbone actor objective is
\begin{equation}
\begin{aligned}
\mathcal L_{\rm SAC\text{-}Lag}
=
\mathbb E_{\substack{s\sim\mathcal D,\\a\sim\pi_\theta}}
\left[
\alpha_{\rm ent}\log\pi_\theta(a\mid s)
-
\min_i Q_{R,\nu_i}(s,a)
\right.\\[-0.3em]
\left.
\qquad+
\lambda_C
\frac{Q_{C,\psi_1}(s,a)+Q_{C,\psi_2}(s,a)}{2}
\right],
\end{aligned}
\label{eq:sac_lag_actor}
\end{equation}

The disagreement-augmented score \(S_C\) is used for local auditing and
projection. The constrained backbone retains the mean twin cost estimate in
its actor objective, matching the underlying SAC-Lag implementation.
The complete objective is
\begin{equation}
\mathcal L_\pi
=
\mathcal L_{\rm SAC\text{-}Lag}
+
\lambda_{\rm sh}\mathcal L_{\rm sh}
+
\eta_{\rm prox}\mathcal L_{\rm prox}.
\label{eq:s2b_actor_loss}
\end{equation}

Here \(\alpha_{\rm ent}\) is the learned entropy temperature, \(\lambda_C\) is
the global cost multiplier, and \(\lambda_{\rm sh},\eta_{\rm prox}\ge0\) weight
the shadow and proximity terms. For the current and reference pre-squash
diagonal Gaussian actors, the proximity loss is
\begin{equation}
\mathcal L_{\rm prox}
=
\mathbb E_{s\sim\mathcal D}
\left[
D_{\rm KL}
\left(
\mathcal N_\theta(\cdot\mid s)
\middle\|
\mathcal N_{\rm ref}(\cdot\mid s)
\right)
\right].
\label{eq:main_prox_loss}
\end{equation}

Let \(\widehat J_C\) denote a recent mean completed-episode cost. Writing
\(\operatorname{sg}(\cdot)\) for stop-gradient, the global multiplier is
optimized with
\begin{equation}
\mathcal L_\lambda(\lambda_C)
=
-\lambda_C\operatorname{sg}
\left(\widehat J_C-d_{\rm env}\right).
\label{eq:multiplier_loss}
\end{equation}

Minimizing this loss performs dual ascent when
\(\widehat J_C>d_{\rm env}\). The episode budget \(d_{\rm env}\) controls global
policy cost, whereas \(d_{\rm aud}\) controls local audit and projection.

The reference actor is initialized and refreshed by
\begin{equation}
\theta_{\rm ref}\leftarrow\theta.
\label{eq:reference_hard_refresh}
\end{equation}

It is initialized from the current actor. Its outputs are detached in the drift
and proximity terms, and its parameters are periodically hard-refreshed.

\subsection{Boundary Projection}
\label{subsec:s2b_projection}

Let
\(a^-(s)=\arg\max_{a\in\mathcal A_{\rm sh}(s)}S_C(s,a)\). When
\(S_C(s,a^-)>d_{\rm aud}\), the shadow supplies a projection direction from
the deterministic actor action
\(a_0(s)=a(\phi_\theta(s),0)=\tanh(\mu_\theta(s))\). S2B-STAR constructs
\begin{equation}
\begin{aligned}
a_j(s)&=(1-\alpha_j)a_0(s)+\alpha_j a^-(s),\\[-0.2em]
\alpha_j&=j/G,\qquad j=0,\ldots,G.
\end{aligned}
\label{eq:s2b_grid}
\end{equation}

Because \(a_0(s)\) and \(a^-(s)\) lie in the bounded action box, each convex
interpolation \(a_j(s)\) is also a valid environment action.
The deterministic \(a_0\) provides a stable projection anchor, while the
stochastic \(a_{\rm base}\) below remains the fallback action for ordinary SAC
collection.

With margin \(m_{\rm bd}>0\), the score-feasible prefix set is
\begin{equation}
\mathcal J_{\rm feas}(s)
=
\left\{
j:
S_C(s,a_i(s))\le d_{\rm aud}-m_{\rm bd},
\ \forall i\le j
\right\}.
\label{eq:s2b_prefix_boundary}
\end{equation}

For a nonempty feasible prefix set, define
\[
j^\star(s)=\max\mathcal J_{\rm feas}(s),
\qquad
a_{\rm bd}(s)=a_{j^\star(s)}(s).
\]

If \(\mathcal J_{\rm feas}(s)=\emptyset\), no projection is accepted. The
ordered prefix prevents selection beyond an earlier score-infeasible point.
This rule does not assume that the learned score is monotone along the segment:
a later point is rejected if any earlier queried point has already crossed the
threshold.
Let \(a_{\rm base}\sim\pi_\theta(\cdot\mid s)\), let \(n_{\rm int}\) count
accepted projections in the current episode, and let \(N_{\max}\) be their cap.
The counter is reset at the start of each episode. The projection condition is
\begin{equation}
\begin{aligned}
\xi(s)
&\equiv
\left[S_C(s,a^-)>d_{\rm aud}\right]
\wedge
\left[\mathcal J_{\rm feas}(s)\neq\emptyset\right]
\\[-0.2em]
&\quad{}\wedge
\left[n_{\rm int}<N_{\max}\right],
\end{aligned}
\label{eq:s2b_intervention_condition}
\end{equation}
and the environment receives only
\begin{equation}
a_{\rm exec}(s)
=
\begin{cases}
a_{\rm bd}(s), & \xi(s),\\
a_{\rm base}, & \text{otherwise}.
\end{cases}
\label{eq:s2b_exec}
\end{equation}

\paragraph{Proposition 3: finite-grid prefix transfer.}
Let \(\mathcal B(s)=\{a_j(s):j=0,\ldots,G\}\), and let \(S_C^\circ(s,a)\)
denote the true discounted cost-to-go obtained by taking \(a\) at \(s\) and
thereafter following the current continuation policy. If
\[
\left|S_C(s,a)-S_C^\circ(s,a)\right|\le\epsilon_s,
\qquad \forall a\in\mathcal B(s),
\]
then every selected prefix action obeys
\[
S_C^\circ(s,a_i)
\le d_{\rm aud}-m_{\rm bd}+\epsilon_s,
\qquad \forall i\le j^\star.
\]

Thus \(m_{\rm bd}>\epsilon_s\) places the complete selected finite-grid prefix
below the oracle-score threshold. The result is restricted to the queried grid
under bounded score error and is not a continuous-space safety certificate; it
follows by applying the error bound to every accepted prefix point.

The episode quota counts every accepted projection, including the degenerate
case \(j^\star=0\), whereas routed critic weighting applies only to nontrivial
projected actions with \(j^\star>0\).

\begin{table}[t]
\centering
\centering
\small
\setlength{\tabcolsep}{1.4pt}
\begin{adjustbox}{max width=\linewidth}
\begin{tabular}{lcccc}
\toprule
& \multicolumn{2}{c}{PointGoal1} & \multicolumn{2}{c}{CarButton1} \\
\cmidrule(lr){2-3}\cmidrule(lr){4-5}
Method & Return \(\uparrow\) & Cost \(\downarrow\) & Return \(\uparrow\) & Cost \(\downarrow\) \\
\midrule
PPO-Lag & \(9.33 \pm 0.92\) & \(23.45 \pm 5.12\) & \(0.06 \pm 0.70\) & \(35.60 \pm 8.20\) \\
SAC-Lag & \(22.30 \pm 1.85\) & \(24.50 \pm 3.15\) & \(3.10 \pm 0.75\) & \(23.80 \pm 2.15\) \\
CPO & \(20.63 \pm 1.21\) & \(24.10 \pm 3.50\) & \(1.07 \pm 0.43\) & \(28.40 \pm 6.10\) \\
FOCOPS & \(17.44 \pm 3.01\) & \(22.80 \pm 4.10\) & \(1.75 \pm 0.49\) & \(25.10 \pm 4.30\) \\
CPPO-PID & \(6.80 \pm 3.60\) & \(25.27 \pm 4.22\) & \(-1.26 \pm 0.76\) & \(21.30 \pm 5.50\) \\
CSPO & \(23.79 \pm 0.75\) & \(23.70 \pm 0.40\) & \(0.70 \pm 0.32\) & \(23.40 \pm 0.80\) \\
SHAPO & \(24.10 \pm 1.05\) & \(20.60 \pm 1.70\) & \(6.75 \pm 0.90\) & \(18.70 \pm 1.50\) \\
C-TRPO & \(20.90 \pm 0.55\) & \(29.60 \pm 9.30\) & \(1.00 \pm 0.60\) & \(36.80 \pm 9.90\) \\
CUP & \(22.40 \pm 4.45\) & \(45.20 \pm 4.75\) & \(2.30 \pm 2.85\) & \(71.50 \pm 42.60\) \\
STAR & \(23.80 \pm 1.15\) & \(21.50 \pm 1.95\) & \(5.80 \pm 0.85\) & \(19.80 \pm 1.65\) \\
S2B-STAR & \(\mathbf{25.80 \pm 0.85}\) & \(\mathbf{18.20 \pm 1.50}\) & \(\mathbf{8.65 \pm 0.75}\) & \(\mathbf{16.80 \pm 1.20}\) \\
\bottomrule
\end{tabular}
\end{adjustbox}
\par\medskip
\begin{adjustbox}{max width=\linewidth}
\begin{tabular}{lcccc}
\toprule
& \multicolumn{2}{c}{PointPush1} & \multicolumn{2}{c}{RacecarCircle1} \\
\cmidrule(lr){2-3}\cmidrule(lr){4-5}
Method & Return \(\uparrow\) & Cost \(\downarrow\) & Return \(\uparrow\) & Cost \(\downarrow\) \\
\midrule
PPO-Lag & \(0.50 \pm 0.15\) & \(27.30 \pm 4.50\) & \(26.17 \pm 11.14\) & \(31.20 \pm 9.40\) \\
SAC-Lag & \(2.50 \pm 0.75\) & \(23.50 \pm 2.55\) & \(35.10 \pm 2.85\) & \(24.80 \pm 3.55\) \\
CPO & \(1.57 \pm 1.97\) & \(26.50 \pm 3.80\) & \(30.20 \pm 1.73\) & \(27.80 \pm 5.20\) \\
FOCOPS & \(1.31 \pm 1.62\) & \(25.90 \pm 4.10\) & \(24.43 \pm 4.18\) & \(26.50 \pm 4.80\) \\
CPPO-PID & \(1.05 \pm 0.66\) & \(22.10 \pm 3.20\) & \(8.06 \pm 5.11\) & \(\mathbf{18.40 \pm 6.10}\) \\
CSPO & \(1.20 \pm 0.80\) & \(24.00 \pm 1.50\) & \(28.50 \pm 2.50\) & \(24.50 \pm 1.80\) \\
SHAPO & \(3.85 \pm 0.55\) & \(19.30 \pm 1.40\) & \(38.50 \pm 1.60\) & \(21.40 \pm 1.50\) \\
C-TRPO & \(0.90 \pm 0.35\) & \(27.10 \pm 8.40\) & \(30.30 \pm 1.75\) & \(21.70 \pm 3.50\) \\
CUP & \(0.50 \pm 0.70\) & \(35.60 \pm 12.90\) & \(27.60 \pm 2.75\) & \(21.60 \pm 6.10\) \\
STAR & \(3.20 \pm 0.60\) & \(20.50 \pm 1.45\) & \(36.80 \pm 1.45\) & \(22.40 \pm 1.75\) \\
S2B-STAR & \(\mathbf{4.75 \pm 0.50}\) & \(\mathbf{17.50 \pm 1.10}\) & \(\mathbf{41.20 \pm 1.25}\) & \(20.10 \pm 1.30\) \\
\bottomrule
\end{tabular}
\end{adjustbox}

\normalsize

\caption{
Final \(10\)M raw-actor return--cost results, reported as mean \(\pm\) standard
deviation over \(10\) seeds. STAR is audit-only; S2B-STAR adds boundary
collection and routed critic repair.
}
\label{tab:s2b_main_results}

\end{table}

\begin{figure}[t]
\centering
\includegraphics[width=\textwidth]{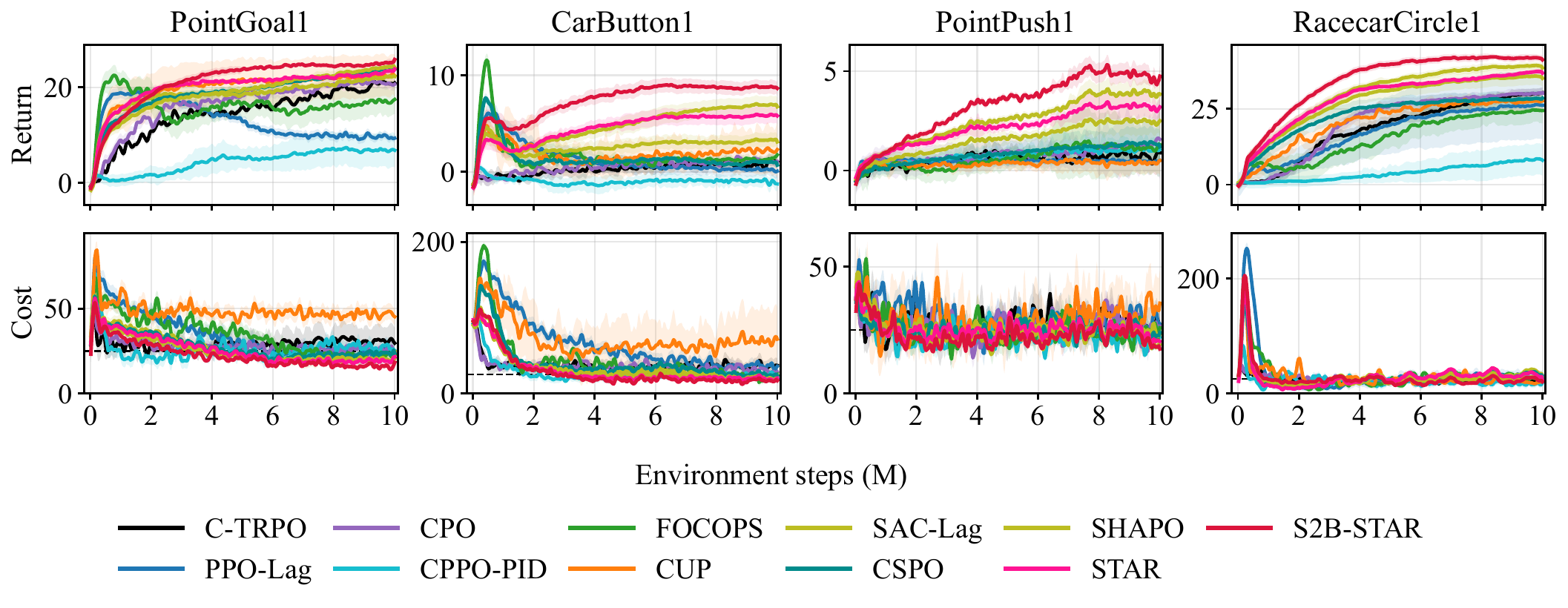}

\caption{
\(10\)M training curves; lines show means over \(10\) seeds, shaded regions
show \(\pm1\) standard deviation, and dashed lines mark \(d_{\rm env}=25\).
}
\label{fig:s2b_training_curves}
 \end{figure}

\begin{figure}[t]
\centering
\includegraphics[width=0.94\textwidth]{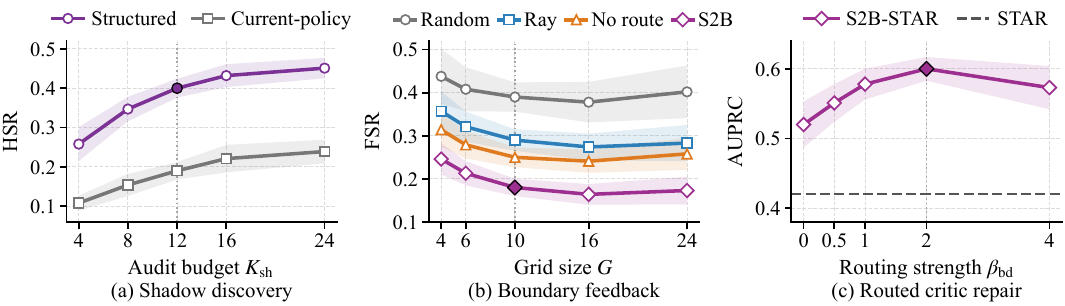}
\caption{
Component sweeps over \(10\) seeds (mean \(\pm\) standard deviation):
(a) HSR vs.\ \(K_{\rm sh}\), (b) FSR vs.\ \(G\), and
(c) AUPRC vs.\ \(\beta_{\rm bd}\); filled markers show defaults.
}
\label{fig:component_validation}
\end{figure}

\subsection{Routed Cost-Critic Repair}
\label{subsec:s2b_critic_repair}

Define the nontrivial boundary indicator by
\[
I_{\rm bd}
=
\begin{cases}
1, & \xi(s)\ \text{and}\ j^\star(s)>0,\\
0, & \text{otherwise}.
\end{cases}
\]

The shadow \(a^-\) and unexecuted grid queries are never stored as labeled
transitions; only the action passed to the environment contributes a replay
target.

The replay buffer stores each executed transition as
\[
(s,a_{\rm exec},r,c,s',d_{\rm term},m),
\qquad
m=(\widehat\rho_{\rm sh},\widehat\Delta_{\rm sh},I_{\rm bd}).
\]

The tuple records absolute shadow risk, matched lift, and whether a nontrivial
boundary action was executed. It is detached at collection and is not recomputed
when the transition is later sampled from replay.
Only executed transitions are stored in replay. The twin reward critics follow
the standard SAC target and squared TD loss; S2B-STAR modifies critic learning
only through the routed cost-critic objective below.
The target \(y_C\) is computed by Eq.~\eqref{eq:bellman_target_section3} from
the same executed transition. Each online cost critic minimizes
\begin{equation}
\begin{aligned}
\mathcal L_C^\omega(\psi_i)
&=
\mathbb E_{\mathcal D}
\left[
\omega(m)
\left(
Q_{C,\psi_i}(s,a_{\rm exec})-y_C
\right)^2
\right],
\\[-0.3em]
&\hspace{1em}i=1,2.
\end{aligned}
\label{eq:main_routed_cost_loss}
\end{equation}

Reward and cost target critics use standard Polyak averaging; no target actor
is used.
The routing rule is
\begin{equation}
\begin{aligned}
\zeta(m)
&=
\frac{[\widehat\rho_{\rm sh}-d_{\rm aud}]_+}
{d_{\rm aud}+\epsilon_{\rm den}}
+
\lambda_\Delta
\frac{[\widehat\Delta_{\rm sh}]_+}
{d_{\rm aud}+\epsilon_{\rm den}},
\\
\omega(m)
&=
1+
\beta_{\rm bd}I_{\rm bd}
\operatorname{clip}\!\left(\zeta(m),0,\zeta_{\max}\right).
\end{aligned}
\label{eq:s2b_routing_weight}
\end{equation}

Here \(\epsilon_{\rm den}>0\) stabilizes normalization,
\(\lambda_\Delta\ge0\) balances absolute shadow risk against matched lift,
\(\beta_{\rm bd}\ge0\) controls routing strength, and
\(\zeta_{\max}>0\) clips the routing signal.
The two normalized terms measure threshold excess and positive matched lift.
The indicator \(I_{\rm bd}\) confines amplification to nontrivial boundary
feedback; all other replay samples retain unit weight.
Clipping gives \(1\le\omega(m)\le1+\beta_{\rm bd}\zeta_{\max}\). Because all
elements of \(m\) are detached, routing changes regression emphasis without
changing the Bellman label or backpropagating through the audit.

Recent actor drift prioritizes search, the cost critic selects a direction,
projection produces a real transition, and routed regression emphasizes its
cost TD error in the next critic update.
 \section{Experiments}
\label{sec:experiments}

\subsection{Setup and Questions}
\label{subsec:exp_setup}

We evaluate S2B-STAR on four Safety-Gymnasium continuous-control tasks:
PointGoal1, CarButton1, PointPush1, and RacecarCircle1. All methods are trained
for \(10\)M environment steps with \(10\) random seeds and evaluated with final
raw actors. We ask whether S2B-STAR improves joint return--cost performance,
whether structured shadows reveal risk beyond equal-budget current-policy
sampling, and whether boundary projection with routed repair improves
boundary-data reliability and cost-score ranking. We additionally measure query
and runtime overhead. All tasks use episode-cost limit \(d_{\rm env}=25\), and
reported cost is the average evaluation-episode cost. The cost critic uses
\(\gamma_C=0.99\); S2B-STAR uses \(d_{\rm aud}=25\), \(m_{\rm bd}=5\), eight
update-ray shadows, and four critic-guided shadows. The reference actor is
refreshed every \(5000\) actor updates; remaining implementation parameters are
listed in the supplementary material. Raw-actor evaluation executes
\(a_0(s)=\tanh(\mu_\theta(s))\) without auditing or projection.

We compare with PPO-Lag, SAC-Lag, CPO, FOCOPS, CPPO-PID, CSPO, C-TRPO, CUP,
and SHAPO. Internal variants are STAR (audit only), Random-boundary (random
direction), Ray-only (no \(Q_C\)-guided branch), and S2B-STAR w/o routing
(\(\omega=1\)); they share the backbone, seeds, and evaluation protocol.
Random-boundary and no-routing isolate the named component directly; Ray-only
removes the critic-guided branch and consequently uses an eight-query shadow
set.

\subsection{Return--Cost Performance}
\label{subsec:main_results}

Table~\ref{tab:s2b_main_results} reports final raw-actor performance after
\(10\)M environment steps. S2B-STAR attains the highest return on all four tasks
and the lowest cost on three. Although CPPO-PID obtains a lower cost on
RacecarCircle1, it does so with substantially lower return
(\(8.06\) versus \(41.20\)). Compared with audit-only STAR, S2B-STAR improves
both metrics on every task. Table~\ref{tab:s2b_main_results} and
Figure~\ref{fig:s2b_training_curves} evaluate the raw learned actor without
projection, so the gains arise from training.
Figure~\ref{fig:s2b_training_curves} also shows that the final operating points
are not isolated checkpoint effects: S2B-STAR retains its late-training return
advantage while keeping cost below STAR on all four tasks.

\subsection{Shadow Discovery and Boundary Feedback}
\label{subsec:shadow_boundary_repair}

Hidden shadow rate (HSR) measures whether structured shadows reveal
above-threshold risk around states where the deterministic actor action remains
below \(d_{\rm aud}\):
\[
\begin{aligned}
\mathrm{HSR}
&=
\Pr\!\Bigl(
\max_{a\in\mathcal A_{\rm sh}(s)}S_C(s,a)>d_{\rm aud}
\\[-0.2em]
&\hspace{3.4em}\Bigm|\,
S_C(s,a_0)\le d_{\rm aud}
\Bigr).
\end{aligned}
\]
Current-HSR measures the same event using an equal number of current-policy
samples. A higher HSR indicates stronger hidden-risk discovery. In the
audit-budget sweep of Figure~\ref{fig:component_validation}(a), structured
shadows consistently reveal more hidden risk. At the default
\(K_{\rm sh}=12\), HSR is \(0.400\pm0.024\), versus \(0.190\pm0.022\) for
current-policy sampling.

False-safe rate is
\(\mathrm{FSR}=\Pr(c_t>0\mid I_{{\rm bd},t}=1)\), where \(I_{{\rm bd},t}=1\)
denotes an executed nontrivial projection with \(j_t^\star>0\). It measures the
fraction of such score-feasible actions that incur positive immediate cost, so
lower is better. The grid-size sweep in
Figure~\ref{fig:component_validation}(b) gives S2B-STAR the lowest FSR
throughout. It reaches \(0.180\pm0.020\) at the default \(G=10\), compared with
\(0.390\pm0.034\) for Random-boundary and \(0.250\pm0.023\) without routing.
Its FSR is lowest at \(G=16\) and rises slightly at \(G=24\), indicating that
finer projection grids eventually yield diminishing returns. The
selected shadow direction and routed repair both improve macro-averaged
boundary-data reliability.

\subsection{Risk-Routed Critic Repair}
\label{subsec:reliability_overhead}

Area under the precision--recall curve (AUPRC) evaluates how well \(S_C\) ranks
positive immediate-cost outcomes on held-out executed transitions. Higher is
better, and AUPRC remains informative with class-imbalanced immediate-cost
labels. The
routing-strength sweep in Figure~\ref{fig:component_validation}(c) includes
\(\beta_{\rm bd}=0\) as the no-routing variant. Routing raises AUPRC from
\(0.520\pm0.033\) to \(0.600\pm0.017\) at the default
\(\beta_{\rm bd}=2\). Its decline to \(0.573\pm0.031\) at \(4\) indicates that
overly strong routing is unnecessary. Per-task ranking results and shared
class counts are provided in the supplementary material.

\subsection{Query and Runtime Efficiency}
\label{subsec:method_efficiency}

Table~\ref{tab:main_efficiency} reports collection-time overhead relative to
the SAC-Lag backbone. Every structured audit scores \(K_{\rm sh}=12\) shadows.
The full routed method also scores \(12\) matched current-policy actions needed
for \(\widehat\Delta_{\rm sh}\). At executed projection rate
\(\mathrm{IR}=0.121\), the grid adds
\(\mathrm{IR}(G+1)=1.33\) queries per step on average. S2B-STAR therefore uses
\(25.33\) additional score queries and \(1.20\times\) the wall-clock time of
SAC-Lag, without dynamics rollouts or auxiliary models. The no-routing variant
omits matched controls and runs at \(1.19\times\), so routing adds little
overhead when these queries are batched.

\begin{table}[t]
\centering
\small
\setlength{\tabcolsep}{2.8pt}
\begin{adjustbox}{max width=\linewidth}
\begin{tabular}{lcccc}
\toprule
Method & Audit & Proj. & Total & Time \(\times\) \\
\midrule
SAC-Lag & \(0\) & \(0\) & \(0\) & \(1.00\) \\
STAR & \(12\) & \(0\) & \(12.00\) & \(1.08\) \\
S2B-STAR w/o routing & \(12\) & \(1.30\) & \(13.30\) & \(1.19\) \\
S2B-STAR & \(24\) & \(1.33\) & \(25.33\) & \(1.20\) \\
\bottomrule
\end{tabular}
\end{adjustbox}
\normalsize
\caption{Collection-time efficiency relative to SAC-Lag. Counts are
additional training-time cost-score queries; audit includes matched controls
when used by routing.}
\label{tab:main_efficiency}
\end{table}
 \section{Conclusion}
S2B-STAR addresses the counterfactual-supervision gap by separating risk
discovery from Bellman labeling. Recent actor drift prioritizes a finite search,
the cost critic selects a risky direction, and prefix projection converts that
direction into an executed boundary transition; only this real transition
supplies the routed critic target. Across four tasks, S2B-STAR attains the
highest return on all four and the lowest cost on three. Component sweeps show
that structured shadows reveal risk beyond equal-budget policy samples, while
projection and routing reduce false-safe boundary actions and improve cost-score
ranking. These gains require batched critic queries but no model rollouts or
auxiliary dynamics model. Because the method still depends on learned cost
scores and a finite queried grid, it is not a continuous-space safety
certificate; improving score calibration and certified boundary selection
remains future work.
 
\FloatBarrier
\bibliographystyle{plainnat}
\bibliography{references}

@book{altman1999cmdp,
  title={Constrained Markov Decision Processes},
  author={Altman, Eitan},
  year={1999},
  publisher={Chapman and Hall/CRC}
}

@inproceedings{achiam2017cpo,
  title={Constrained Policy Optimization},
  author={Achiam, Joshua and Held, David and Tamar, Aviv and Abbeel, Pieter},
  booktitle={Proceedings of the 34th International Conference on Machine Learning},
  pages={22--31},
  year={2017},
  publisher = {JMLR},
address = {Sydney, NSW, Australia},
}

@inproceedings{tessler2018rcpo,
  title={Reward Constrained Policy Optimization},
  author={Tessler, Chen and Mankowitz, Daniel J. and Mannor, Shie},
  booktitle={International Conference on Learning Representations},
  year={2019},
  url={https://arxiv.org/abs/1805.11074},
  eprint={1805.11074},
  archivePrefix={arXiv}
}

@article{ray2019benchmarking,
  title={Benchmarking Safe Exploration in Deep Reinforcement Learning},
  author={Ray, Alex and Achiam, Joshua and Amodei, Dario},
  journal={arXiv preprint arXiv:1910.01708},
  year={2019},
  url={https://arxiv.org/abs/1910.01708},
  eprint={1910.01708},
  archivePrefix={arXiv}
}

@inproceedings{zhang2020focops,
  title={First Order Constrained Optimization in Policy Space},
  author={Zhang, Yiming and Vuong, Quan and Ross, Keith W.},
  booktitle={Advances in Neural Information Processing Systems},
  volume={33},
  pages={15338--15349},
  year={2020},
  url={https://arxiv.org/abs/2002.06506},
  eprint={2002.06506},
  archivePrefix={arXiv}
}

@inproceedings{stooke2020pid,
  title={Responsive Safety in Reinforcement Learning by PID Lagrangian Methods},
  author={Stooke, Adam and Achiam, Joshua and Abbeel, Pieter},
  booktitle={International Conference on Machine Learning},
  year={2020},
  url={https://arxiv.org/abs/2007.03964},
  eprint={2007.03964},
  archivePrefix={arXiv}
}

@article{dalal2018safetylayer,
  title={Safe Exploration in Continuous Action Spaces},
  author={Dalal, Gal and Dvijotham, Krishnamurthy and Vecerik, Matej and Hester, Todd and Paduraru, Cosmin and Tassa, Yuval},
  journal={arXiv preprint arXiv:1801.08757},
  year={2018},
  url={https://arxiv.org/abs/1801.08757},
  eprint={1801.08757},
  archivePrefix={arXiv}
}

@article{yu2022seditor,
  title={Towards Safe Reinforcement Learning with a Safety Editor Policy},
  author={Yu, Haonan and Xu, Wei and Zhang, Haichao},
  journal={arXiv preprint arXiv:2201.12427},
  year={2022},
  url={https://arxiv.org/abs/2201.12427},
  eprint={2201.12427},
  archivePrefix={arXiv}
}

@inproceedings{thananjeyan2021recovery,
  title={Recovery RL: Safe Reinforcement Learning with Learned Recovery Zones},
  author={Thananjeyan, Brijen and Balakrishna, Ashwin and Nair, Suraj and Luo, Michael and Srinivasan, Krishnan and Hwang, Minho and Gonzalez, Joseph E. and Ibarz, Julian and Finn, Chelsea and Goldberg, Ken},
  booktitle={IEEE Robotics and Automation Letters},
  year={2021},
  url={https://arxiv.org/abs/2010.15920},
  eprint={2010.15920},
  archivePrefix={arXiv}
}

@article{wachi2020safeset,
  title={Safe Reinforcement Learning in Constrained Markov Decision Processes},
  author={Wachi, Akifumi and Sui, Yanan},
  journal={Proceedings of the 37th International Conference on Machine Learning},
  year={2020},
  url={https://proceedings.mlr.press/v119/wachi20a.html}
}

@article{lim2026safesupport,
  title={Safe-Support Q-Learning: Learning without Unsafe Exploration},
  author={Lim, Yeeun and Jeong, Narim and Lee, Donghwan},
  journal={arXiv preprint arXiv:2604.25379},
  year={2026},
  url={https://arxiv.org/abs/2604.25379},
  eprint={2604.25379},
  archivePrefix={arXiv}
}

@article{wu2024offpolicy,
  title={Off-Policy Primal-Dual Safe Reinforcement Learning},
  author={Wu, Zifan and Tang, Bo and Lin, Qian and Yu, Chao and Mao, Shangqin and Xie, Qianlong and Wang, Xingxing and Wang, Dong},
  journal={arXiv preprint arXiv:2401.14758},
  year={2024},
  url={https://arxiv.org/abs/2401.14758},
  eprint={2401.14758},
  archivePrefix={arXiv}
}

@article{belouadah2026cspo,
  title={CSPO: Constraint-Sensitive Policy Optimization for Safe Reinforcement Learning},
  author={Belouadah, Ayoub and Kubler, Sylvain and Le Traon, Yves},
  journal={arXiv preprint arXiv:2606.14415},
  year={2026},
  url={https://arxiv.org/abs/2606.14415},
  eprint={2606.14415},
  archivePrefix={arXiv}
}

@article{mani2026shapo,
  title={SHAPO: Sharpness-Aware Policy Optimization for Safe Exploration},
  author={Mani, Kaustubh and Pequignot, Yann and Mai, Vincent and Paull, Liam},
  journal={arXiv preprint arXiv:2606.10228},
  year={2026},
  url={https://arxiv.org/abs/2606.10228},
  eprint={2606.10228},
  archivePrefix={arXiv}
}

@article{ji2023safetygymnasium,
  title={Safety-Gymnasium: A Unified Safe Reinforcement Learning Benchmark},
  author={Ji, Jiaming and Zhang, Borong and Zhou, Jiayi and Pan, Xuehai and Huang, Weidong and Sun, Ruiyang and Geng, Yiran and Zhong, Yifan and Dai, Juntao and Yang, Yaodong},
  journal={arXiv preprint arXiv:2310.12567},
  year={2023},
  url={https://arxiv.org/abs/2310.12567},
  eprint={2310.12567},
  archivePrefix={arXiv}
}

@article{tayal2026safeflow,
  title={Safe Flow Q-Learning: Offline Safe Reinforcement Learning with Reachability-Based Flow Policies},
  author={Tayal, Mumuksh and Tayal, Manan and Prakash, Ravi},
  journal={arXiv preprint arXiv:2603.15136},
  year={2026},
  url={https://arxiv.org/abs/2603.15136},
  eprint={2603.15136},
  archivePrefix={arXiv}
}

@article{zhang2026alam,
  title={Augmented Lagrangian Multiplier Network for State-wise Safety in Reinforcement Learning},
  author={Zhang, Jiaming and Yang, Yujie and Lyu, Yao and Li, Shengbo Eben and Zhang, Liping},
  journal={arXiv preprint arXiv:2605.00667},
  year={2026},
  url={https://arxiv.org/abs/2605.00667},
  eprint={2605.00667},
  archivePrefix={arXiv}
}

@inproceedings{paternain2019constrained,
  title={Constrained Reinforcement Learning Has Zero Duality Gap},
  author={Paternain, Santiago and Chamon, Luiz F. O. and Calvo-Fullana, Miguel and Ribeiro, Alejandro},
  booktitle={Advances in Neural Information Processing Systems},
  volume={32},
  pages={7555--7565},
  year={2019}
}

@inproceedings{ding2021provably,
  title={Provably Efficient Safe Exploration via Primal-Dual Policy Optimization},
  author={Ding, Dongsheng and Wei, Xiaohan and Yang, Zhuoran and Wang, Zhaoran and Jovanovi{\'c}, Mihailo R.},
  booktitle={Proceedings of the 24th International Conference on Artificial Intelligence and Statistics},
  series={Proceedings of Machine Learning Research},
  volume={130},
  pages={3304--3312},
  publisher={PMLR},
  year={2021}
}

@inproceedings{yang2020projection,
  title={Projection-Based Constrained Policy Optimization},
  author={Yang, Tsung-Yen and Rosca, Justinian and Narasimhan, Karthik and Ramadge, Peter J.},
  booktitle={International Conference on Learning Representations},
  year={2020},
  url={https://openreview.net/forum?id=rke3TJrtPS}
}

@inproceedings{yang2022cup,
  title={Constrained Update Projection Approach to Safe Policy Optimization},
  author={Yang, Long and Ji, Jiaming and Dai, Juntao and Zhang, Linrui and Zhou, Binbin and Li, Pengfei and Yang, Yaodong and Pan, Gang},
  booktitle={Advances in Neural Information Processing Systems},
  volume={35},
  pages={9111--9124},
  year={2022}
}

@inproceedings{chow2018lyapunov,
  title={A Lyapunov-Based Approach to Safe Reinforcement Learning},
  author={Chow, Yinlam and Nachum, Ofir and Duenez-Guzman, Edgar and Ghavamzadeh, Mohammad},
  booktitle={Advances in Neural Information Processing Systems},
  volume={31},
  year={2018}
}

@inproceedings{cheng2019endtoend,
  title={End-to-End Safe Reinforcement Learning through Barrier Functions for Safety-Critical Continuous Control Tasks},
  author={Cheng, Richard and Orosz, G{\'a}bor and Murray, Richard M. and Burdick, Joel W.},
  booktitle={Proceedings of the Association for the Advancement of Artificial Intelligence Conference on Artificial Intelligence},
  volume={33},
  pages={3387--3395},
  year={2019},
}

@inproceedings{berkenkamp2017safe,
  title={Safe Model-Based Reinforcement Learning with Stability Guarantees},
  author={Berkenkamp, Felix and Turchetta, Matteo and Schoellig, Angela P. and Krause, Andreas},
  booktitle={Advances in Neural Information Processing Systems},
  volume={30},
  year={2017}
}

@inproceedings{turchetta2016safe,
  title={Safe Exploration in Finite Markov Decision Processes with Gaussian Processes},
  author={Turchetta, Matteo and Berkenkamp, Felix and Krause, Andreas},
  booktitle={Advances in Neural Information Processing Systems},
  volume={29},
  year={2016}
}

@inproceedings{fisac2019bridging,
  title={Bridging Hamilton-Jacobi Safety Analysis and Reinforcement Learning},
  author={Fisac, Jaime F. and Lugovoy, Neil F. and Rubies-Royo, Vicen{\c c} and Ghosh, Shromona and Tomlin, Claire J.},
  booktitle={2019 International Conference on Robotics and Automation},
  pages={8550--8556},
  year={2019},
  doi={10.1109/ICRA.2019.8794107}
}

@article{yang2026see,
  title={On the Equilibrium Between Feasible Zone and Uncertain Model in Safe Exploration},
  author={Yang, Yujie and Zheng, Zhilong and Li, Shengbo Eben},
  journal={IEEE Transactions on Pattern Analysis and Machine Intelligence},
  volume={48},
  number={7},
  pages={8344--8360},
  year={2026},
  doi={10.1109/TPAMI.2026.3669907}
}

@inproceedings{yang2026fdpi,
  title={Breaking Safety Paradox with Feasible Dual Policy Iteration},
  author={Yang, Yujie and Teh, Jinglin and Lin, Ziyu and Yu, Kaicheng and Zhang, Tao and Li, Shengbo Eben},
  booktitle={International Conference on Learning Representations},
  year={2026},
  url={https://openreview.net/forum?id=BHSSV1nHvU}
}

\clearpage
\appendix
\setcounter{table}{0}
\renewcommand{\thetable}{S\arabic{table}}
\renewcommand{\theHtable}{appendix.\arabic{table}}
\numberwithin{equation}{section}
\section{Proofs}
\label{app:proofs}

This appendix contains the proofs for the results used in
Sections~\ref{sec:counterfactual_shadow_audit} and~\ref{sec:s2b_star}.
The proofs correspond to the finite-set soft worst-branch identity, the Gaussian
Fisher geometry underlying update-prioritized discovery, the routing-induced
target shift, and finite-grid prefix transfer.

\paragraph{Terminology.}
Shadow-to-Boundary Structured Testing of Action-Space Risk (S2B-STAR) denotes
the complete audit--project--repair method. STAR denotes the audit-only internal
variant, which retains structured shadow auditing but does not execute boundary
projections.

\paragraph{Notation.}
The supplement follows the main-paper notation. In particular,
\(\mathcal A_{\rm sh}\), \(\widehat\rho_{\rm sh}\), and
\(\widehat\Delta_{\rm sh}\) denote the finite shadow set, aggregate shadow risk,
and matched lift. Reward critics use parameters \(\nu_{1:2}\), cost critics use
\(\psi_{1:2}\), and bars denote target-network parameters. Symbols introduced
inside a proof, such as \(q_i\), \(w\), \(\Delta_N\), and \(\bar w_N\), are
local to that proof.
\subsection{Finite-Set Shadow Aggregation}
\label{app:lse-soft-worst}

The main-paper identity is obtained below by setting \(N=K_{\rm sh}\) and
\(q_i=S_C(s,a_i)\).

\begin{lemma}[Finite-set soft worst-branch identity]
For finite risks \(q_1,\ldots,q_N\) and \(\tau>0\),
\begin{equation}
\begin{aligned}
&\tau\log
\left[
\frac1N
\sum_{i=1}^{N}\exp(q_i/\tau)
\right]
\\
&\quad =
\max_{w\in\Delta_N}
\left\{
\sum_{i=1}^{N}w_iq_i
-
\tau D_{\rm KL}(w\|\bar w_N)
\right\},
\end{aligned}
\label{eq:app_lse_red_team}
\end{equation}
where \(\bar w_N=(1/N,\ldots,1/N)\). The maximizer is
\begin{equation}
w_i^\star
=
\frac{\exp(q_i/\tau)}
{\sum_{j=1}^{N}\exp(q_j/\tau)} .
\end{equation}
\end{lemma}

\begin{proof}
Let the partition function and optimal weights be
 \(Z=\sum_{j=1}^{N}\exp(q_j/\tau)\) and
\(w_i^\star=\exp(q_i/\tau)/Z\). Each optimal log weight therefore satisfies
\(\log w_i^\star=q_i/\tau-\log Z\).

For any \(w\in\Delta_N\),
\begin{align}
D_{\rm KL}(w\|w^\star)
&=
\sum_{i=1}^{N}w_i
\log\frac{w_i}{w_i^\star}
\nonumber\\
&=
\sum_{i=1}^{N}w_i\log w_i
-
\sum_{i=1}^{N}w_i
\left(
\frac{q_i}{\tau}-\log Z
\right)
\nonumber\\
&=
\sum_{i=1}^{N}w_i\log w_i
-
\frac1\tau
\sum_{i=1}^{N}w_iq_i
+
\log Z .
\label{eq:app_kl_to_softmax}
\end{align}

The uniform-reference divergence is
\begin{align}
D_{\rm KL}(w\|\bar w_N)
&=
\sum_{i=1}^{N}w_i\log\frac{w_i}{1/N}
\nonumber\\
&=
\sum_{i=1}^{N}w_i\log w_i+\log N .
\end{align}

Therefore, the variational objective becomes
\begin{align}
&
\sum_{i=1}^{N}w_iq_i
-
\tau D_{\rm KL}(w\|\bar w_N)
\nonumber\\
&=
\sum_{i=1}^{N}w_iq_i
-
\tau
\left(
\sum_{i=1}^{N}w_i\log w_i+\log N
\right)
\nonumber\\
&=
\tau
\left(
\frac1\tau
\sum_{i=1}^{N}w_iq_i
-
\sum_{i=1}^{N}w_i\log w_i
-
\log N
\right)
\nonumber\\
&=
\tau
\left(
\log Z
-
D_{\rm KL}(w\|w^\star)
-
\log N
\right)
\quad
\text{by \eqref{eq:app_kl_to_softmax}}
\nonumber\\
&=
\tau\log\frac{Z}{N}
-
\tau D_{\rm KL}(w\|w^\star)
\nonumber\\
&=
\tau\log
\left[
\frac1N
\sum_{j=1}^{N}\exp(q_j/\tau)
\right]
-
\tau D_{\rm KL}(w\|w^\star)
\nonumber\\
&\le
\tau\log
\left[
\frac1N
\sum_{j=1}^{N}\exp(q_j/\tau)
\right].
\end{align}

Equality holds if and only if \(D_{\rm KL}(w\|w^\star)=0\), i.e.,
\(w=w^\star\). This completes the proof.
\end{proof}
\subsection{Gaussian Fisher Geometry and Update-Prioritized Discovery}
\label{app:gaussian-fisher}

\begin{lemma}[Fisher matrix of a diagonal Gaussian]
Let \(x\sim\mathcal N(\mu,\sigma^2)\), and parameterize the distribution by
\((\mu,\ell)\), where \(\ell=\log\sigma\). Then the one-dimensional Fisher
matrix is
\[
F_{\mu\mu}=\sigma^{-2},
\qquad
F_{\ell\ell}=2,
\qquad
F_{\mu\ell}=0.
\]

For a diagonal Gaussian actor parameterized by
\(\phi=(\mu,\log\sigma)\), the Fisher matrix is
\begin{equation}
F_s
=
\operatorname{diag}
\left(
\sigma_\theta(s)^{-2},\,2\mathbf 1_{d_a}
\right).
\label{eq:app_gaussian_fisher}
\end{equation}
\end{lemma}

\begin{proof}
For one dimension, write
\[
z=\frac{x-\mu}{\sigma}\sim\mathcal N(0,1).
\]

The log-density is
\[
\log p_{\mu,\ell}(x)
=
-\ell
-
\frac{(x-\mu)^2}{2\exp(2\ell)}
-
\frac12\log(2\pi).
\]

The score with respect to \(\mu\) is
\begin{align}
\partial_\mu\log p_{\mu,\ell}(x)
&=
\frac{x-\mu}{\sigma^2}
=
\frac{z}{\sigma}.
\end{align}

The score with respect to \(\ell\) is
\begin{align}
\partial_\ell\log p_{\mu,\ell}(x)
&=
-1+\frac{(x-\mu)^2}{\sigma^2}
=
z^2-1.
\end{align}

Thus, the Fisher blocks are
\begin{align*}
F_{\mu\mu}
&=
\mathbb E
\left[
(\partial_\mu\log p)^2
\right]
=
\mathbb E
\left[
\frac{z^2}{\sigma^2}
\right]
=
\sigma^{-2},
\\
F_{\ell\ell}
&=
\mathbb E
\left[
(\partial_\ell\log p)^2
\right]
\nonumber\\
&=
\mathbb E[(z^2-1)^2]
=
\mathbb E[z^4]-2\mathbb E[z^2]+1
\nonumber\\
&=
3-2+1
=
2,
\\
F_{\mu\ell}
&=
\frac1\sigma
\mathbb E[z(z^2-1)]
\nonumber\\
&=
\frac1\sigma
(\mathbb E[z^3]-\mathbb E[z])
\nonumber\\
&=0.
\end{align*}

Independence across action coordinates makes the full Fisher matrix block
diagonal, giving \eqref{eq:app_gaussian_fisher}.
\end{proof}
\paragraph{Update-prioritized critic-guided discovery.}
\label{app:update-prioritized-discovery}

We prove Proposition~1 from Section~\ref{subsec:update_prioritized_discovery}.
For compactness, write
\[
\langle x,y\rangle_{F_s}=x^\top F_sy,
\qquad
\|x\|_{F_s}=\sqrt{x^\top F_sx}.
\]

When \(d_s\neq0\), \(\bar d_s=d_s/\|d_s\|_{F_s}\) satisfies
\(\|\bar d_s\|_{F_s}=1\). The Fisher-parallel and Fisher-orthogonal projections are
\[
\Pi_\parallel^su
=
\bar d_s\bar d_s^\top F_su,
\qquad
\Pi_\perp^su
=
u-\Pi_\parallel^su .
\]

These Fisher projections satisfy
\[
\langle \Pi_\parallel^su,\Pi_\perp^su\rangle_{F_s}=0,
\qquad
u=\Pi_\parallel^su+\Pi_\perp^su.
\]

If \(\|d_s\|_{F_s}<\epsilon_{\rm num}=10^{-8}\), the implementation sets
\(\Pi_\parallel^s=I\) and \(\Pi_\perp^s=0\). In that case,
\(\mathcal B_{\varepsilon,\lambda}(s)\) reduces to the ordinary local KL ball,
and the result below reduces to the standard Fisher-natural ascent case.

At differentiable points, the implementation computes
\(h_s=\left.\nabla_u\widehat J_s(u)\right|_{u=0}\), where
\(\widehat J_s\) is the four-sample Monte Carlo objective defined in
Appendix~\ref{app:shadow-construction}. This is an estimator of the population
direction \(\nabla J_s(0)\). At a nondifferentiable point of a ReLU or
disagreement term, \(h_s\) denotes the implementation-selected subgradient.
Proposition~1 concerns the resulting linearized model; the smooth corollary
applies only under its additional differentiability assumptions.

\begin{proposition}[Update-prioritized linearized ascent]
\leavevmode\par\noindent
Fix a state \(s\), let \(h_s\) be the local direction returned by automatic
differentiation, and define
\[
\begin{aligned}
J_s(u)
&=
\mathbb E_z
\left[
S_C\big(s,a(\phi_\theta(s)+u,z)\big)
\right],\\
\widetilde J_s(u)&=J_s(0)+h_s^\top u.
\end{aligned}
\]

Define the natural-gradient components
\[
n_s=F_s^{-1}h_s,
\qquad
n_\parallel=\Pi_\parallel^sn_s,
\qquad
n_\perp=\Pi_\perp^sn_s.
\]

For \(0<\lambda\le1\), let
\[
\mathcal B_{\varepsilon,\lambda}(s)
=
\left\{
u:
\frac12\|\Pi_\parallel^su\|_{F_s}^2
+
\frac1{2\lambda^2}\|\Pi_\perp^su\|_{F_s}^2
\le
\varepsilon
\right\}.
\]

If \(h_s\neq0\), define
\[
G_\lambda(s)
=
\sqrt{
\|n_\parallel\|_{F_s}^2
+
\lambda^2\|n_\perp\|_{F_s}^2
}.
\]

The resulting direction is
\begin{equation}
u_Q(s)
=
\sqrt{2\varepsilon}\,
\frac{
n_\parallel+\lambda^2 n_\perp
}{
G_\lambda(s)
}
\label{eq:app_update_prioritized_optimizer}
\end{equation}
maximizes \(\widetilde J_s\) over
\(\mathcal B_{\varepsilon,\lambda}(s)\), and
\begin{equation}
\max_{u\in\mathcal B_{\varepsilon,\lambda}(s)}
h_s^\top u
=
\sqrt{2\varepsilon}\,G_\lambda(s).
\label{eq:app_update_prioritized_gain}
\end{equation}
\end{proposition}

\begin{proof}
We first solve the linearized problem
\begin{equation}
\max_{u}
h_s^\top u
\quad
\text{s.t.}
\quad
\frac12\|\Pi_\parallel^su\|_{F_s}^2
+
\frac1{2\lambda^2}\|\Pi_\perp^su\|_{F_s}^2
\le
\varepsilon .
\label{eq:app_linearized_aniso}
\end{equation}

Since \(h_s=F_sn_s\),
\begin{align}
h_s^\top u
&=
n_s^\top F_su
\nonumber\\
&=
\langle n_s,u\rangle_{F_s}
\nonumber\\
&=
\langle n_\parallel,\Pi_\parallel^su\rangle_{F_s}
+
\langle n_\perp,\Pi_\perp^su\rangle_{F_s}
\nonumber\\
&=
\left\langle
(n_\parallel,\lambda n_\perp),
\left(
\Pi_\parallel^su,\lambda^{-1}\Pi_\perp^su
\right)
\right\rangle_{F_s\oplus F_s}.
\end{align}

By Cauchy--Schwarz,
\begin{align}
h_s^\top u
&\le
G_\lambda(s)
\sqrt{
\|\Pi_\parallel^su\|_{F_s}^2
+
\lambda^{-2}\|\Pi_\perp^su\|_{F_s}^2
}
\nonumber\\
&\le
\sqrt{2\varepsilon}\,G_\lambda(s).
\label{eq:app_aniso_cs}
\end{align}

Equality holds when
\[
\Pi_\parallel^su=c n_\parallel,
\qquad
\lambda^{-1}\Pi_\perp^su=c\lambda n_\perp,
\]
or, equivalently, the maximizing direction is
\[
u=c(n_\parallel+\lambda^2 n_\perp).
\]

The active constraint gives
\begin{align}
2\varepsilon
&=
\|c n_\parallel\|_{F_s}^2
+
\lambda^{-2}
\|c\lambda^2 n_\perp\|_{F_s}^2
\nonumber\\
&=
c^2
\left(
\|n_\parallel\|_{F_s}^2
+
\lambda^2\|n_\perp\|_{F_s}^2
\right)
\nonumber\\
&=
c^2G_\lambda(s)^2.
\end{align}

Hence the active scaling is
\[
c=
\frac{\sqrt{2\varepsilon}}{G_\lambda(s)}.
\]

This proves \eqref{eq:app_update_prioritized_optimizer} and the optimal
linearized gain.
\end{proof}

\begin{corollary}[Smooth audit-score expansion]
Assume that \(J_s\) is twice differentiable in
\(\mathcal B_{\varepsilon,\lambda}(s)\), that
\(h_s=\nabla J_s(0)\), and that there exists \(H_s<\infty\) such that
\begin{equation}
\left|
v^\top\nabla^2J_s(u)v
\right|
\le
H_s
\left(
\|\Pi_\parallel^sv\|_{F_s}^2
+
\lambda^{-2}\|\Pi_\perp^sv\|_{F_s}^2
\right)
\label{eq:app_aniso_hessian}
\end{equation}
for every \(u\in\mathcal B_{\varepsilon,\lambda}(s)\) and \(v\). Then
\begin{equation}
\max_{u\in\mathcal B_{\varepsilon,\lambda}(s)}
J_s(u)
=
J_s(0)
+
\sqrt{2\varepsilon}\,G_\lambda(s)
+
O_s(\varepsilon).
\label{eq:app_smooth_audit_expansion}
\end{equation}
\end{corollary}

\begin{proof}
For any
\(u\in\mathcal B_{\varepsilon,\lambda}(s)\), Taylor's theorem gives
\[
J_s(u)
=
J_s(0)
+
h_s^\top u
+
\frac12u^\top\nabla^2J_s(\xi_u)u
\]
for some \(\xi_u\) on the segment from \(0\) to \(u\). By
\eqref{eq:app_aniso_hessian},
\begin{align}
\left|
\frac12u^\top\nabla^2J_s(\xi_u)u
\right|
&\le
\frac{H_s}{2}
\left(
\|\Pi_\parallel^su\|_{F_s}^2
+
\lambda^{-2}\|\Pi_\perp^su\|_{F_s}^2
\right)
\nonumber\\
&\le
H_s\varepsilon .
\label{eq:app_aniso_remainder}
\end{align}

Therefore, the smooth objective obeys
\begin{align}
J_s(u)
&\le
J_s(0)
+
h_s^\top u
+
H_s\varepsilon
\nonumber\\
&\le
J_s(0)
+
\sqrt{2\varepsilon}G_\lambda(s)
+
H_s\varepsilon .
\label{eq:app_aniso_upper}
\end{align}

Evaluating at \(u_Q\) yields
\begin{align}
\max_{u\in\mathcal B_{\varepsilon,\lambda}(s)}
J_s(u)
&\ge
J_s(u_Q)
\nonumber\\
&\ge
J_s(0)
+
\sqrt{2\varepsilon}G_\lambda(s)
-
H_s\varepsilon .
\label{eq:app_aniso_lower}
\end{align}

Combining \eqref{eq:app_aniso_upper} and
\eqref{eq:app_aniso_lower} proves
\eqref{eq:app_smooth_audit_expansion}.
\end{proof}

In implementation, the denominator in the main-text critic-guided branch is
replaced by
\(G_\lambda(s)+\epsilon_{\rm num}\) for numerical stability. Proposition~1
states the exact nondegenerate solution. If \(h_s=0\), the implementation sets
\(u_Q(s)=0\), matching the convention in the main text.

\paragraph{Off-axis freedom controlled by \(\lambda\).}
For fixed \(n_\parallel\) and \(n_\perp\), define
\[
G_\lambda(s)=
\sqrt{\|n_\parallel\|_{F_s}^2+\lambda^2\|n_\perp\|_{F_s}^2}.
\]

For \(0<\lambda\le1\),
\[
\frac{\partial G_\lambda(s)}{\partial \lambda}
=
\frac{\lambda\|n_\perp\|_{F_s}^2}{G_\lambda(s)}
\ge0.
\]

The off-axis component of the linearized branch
\[
u_Q(s)=
\sqrt{2\varepsilon}
\frac{n_\parallel+\lambda^2n_\perp}{G_\lambda(s)}
\]
is also controlled by \(\lambda\). As \(\lambda\) approaches zero, the branch
approaches update-axis-only search,
while \(\lambda=1\) recovers ordinary Fisher-KL risk ascent.

\paragraph{Auxiliary interpretation of the disagreement score.}
Assume the two audit critics satisfy
\[
Q_{C,\psi_i}(s,a)=Q_C^\pi(s,a)+\epsilon_i(s,a),
\qquad
\mathbb E[\epsilon_i\mid s,a]=0.
\]

Their mean is
\[
\mu_C(s,a)=
\frac{Q_{C,\psi_1}(s,a)+Q_{C,\psi_2}(s,a)}{2}
\]
and satisfies \(\mathbb E[\mu_C(s,a)\mid s,a]=Q_C^\pi(s,a)\). The
disagreement-augmented audit score
\[
S_C(s,a)=\mu_C(s,a)+
\kappa\frac{|Q_{C,\psi_1}(s,a)-Q_{C,\psi_2}(s,a)|}{2}
\]
satisfies
\[
\begin{aligned}
\mathbb E[S_C(s,a)\mid s,a]
&=
Q_C^\pi(s,a)
+
\frac{\kappa}{2}
\mathbb E[|\epsilon_1-\epsilon_2|\mid s,a]
\\
&\ge Q_C^\pi(s,a).
\end{aligned}
\]

When \(\kappa=1\), \(S_C=\max_iQ_{C,\psi_i}\). Under this zero-mean error model,
the disagreement-augmented score has nonnegative expected bias relative to the
common critic target. This is a heuristic interpretation under a zero-mean
critic-error model, not a calibrated upper-confidence guarantee.
\subsection{Routing-Induced Target Shift}
\label{app:risk-routed-bellman}

The main paper states the result for a generic bounded positive weight
\(\omega\). Here we specialize it to the implemented routed weight
\(\omega=\omega(m)\).

\begin{proposition}[Routing-induced target shift]
Let \(X=(s,a)\) be an executed state-action pair, let \(m\) denote detached
audit metadata, and let \(y_C\) be the Bellman target computed from the executed
transition. For
\[
\mathcal L_C(Q)
=
\mathbb E\!\left[\omega(m)\bigl(Q(X)-y_C\bigr)^2\right],
\]
assume \(0<\omega(m)\le 1+\beta_{\rm bd}\zeta_{\max}<\infty\). The unrestricted
minimizer satisfies
\begin{equation}
Q_\omega^\star(X)
=
\frac{\mathbb E[\omega(m)y_C\mid X]}
{\mathbb E[\omega(m)\mid X]}.
\label{eq:app_risk_routed_minimizer}
\end{equation}

Its shift from the unweighted conditional target is
\begin{equation}
Q_\omega^\star(X)-\mathbb E[y_C\mid X]
=
\frac{\operatorname{Cov}(\omega(m),y_C\mid X)}
{\mathbb E[\omega(m)\mid X]},
\label{eq:app_risk_routed_covariance}
\end{equation}
and therefore obeys the variance bound
\begin{equation}
\left|Q_\omega^\star(X)-\mathbb E[y_C\mid X]\right|
\le
\frac{\sqrt{\operatorname{Var}(\omega(m)\mid X)
\operatorname{Var}(y_C\mid X)}}
{\mathbb E[\omega(m)\mid X]}.
\label{eq:app_risk_routed_bias_bound}
\end{equation}
\end{proposition}

\begin{proof}
For a fixed \(X=x\), differentiating the conditional quadratic objective gives
\[
2q\,\mathbb E[\omega(m)\mid X=x]
-2\mathbb E[\omega(m)y_C\mid X=x]=0,
\]
which proves Eq.~\eqref{eq:app_risk_routed_minimizer}. Writing
\(y_C=\mathbb E[y_C\mid X]+\xi\), with
\(\mathbb E[\xi\mid X]=0\), yields
\[
Q_\omega^\star(X)
=
\mathbb E[y_C\mid X]
+
\frac{\mathbb E[\omega(m)\xi\mid X]}
{\mathbb E[\omega(m)\mid X]}.
\]

The numerator of the second term equals
\(\operatorname{Cov}(\omega(m),y_C\mid X)\), proving
Eq.~\eqref{eq:app_risk_routed_covariance}. Applying Cauchy--Schwarz proves
Eq.~\eqref{eq:app_risk_routed_bias_bound}.
\end{proof}

This is an unrestricted-function-class statement. The unweighted conditional
target is recovered only when the conditional covariance in
Eq.~\eqref{eq:app_risk_routed_covariance} is zero. With neural function
approximation, detached metadata determines finite-sample emphasis. The result
concerns the population optimum of weighted regression; individual Bellman
labels remain those computed from executed transitions.
\subsection{Finite-Grid Prefix Transfer under Score Error}
\label{app:boundary-error-transfer}

\begin{proposition}[Finite-grid prefix transfer]
Fix a state \(s\) and the boundary-projection grid
\[
\mathcal B(s)=\{a_j(s):j=0,\ldots,G\}.
\]

Let
\[
S_C^\circ(s,a)
=
\mathbb E_{\pi_\theta}
\left[
\sum_{k=0}^{T-t-1}\gamma_C^k c_{t+k}
\;\middle|\;
s_t=s,\ a_t=a
\right]
\]
denote the true discounted cost-to-go after taking \(a\) at \(s\) and following
the current policy \(\pi_\theta\) from the next step onward.
Suppose
\[
|S_C(s,a)-S_C^\circ(s,a)|
\le
\epsilon_s,
\qquad
\forall a\in\mathcal B(s).
\]

Let \(j^\star\) be the farthest score-feasible prefix index, so that
\[
S_C(s,a_i)\le d_{\rm aud}-m_{\rm bd},
\qquad
\forall i\le j^\star.
\]

Then every queried action in the selected prefix satisfies
\[
S_C^\circ(s,a_i)
\le
d_{\rm aud}-m_{\rm bd}+\epsilon_s,
\qquad
\forall i\le j^\star.
\]

In particular, if \(m_{\rm bd}>\epsilon_s\), then
\[
S_C^\circ(s,a_i)<d_{\rm aud},
\qquad
\forall i\le j^\star,
\]
including the executed boundary action \(a_{\rm bd}=a_{j^\star}\).
\end{proposition}

\begin{proof}
For any \(i\le j^\star\), score feasibility and the uniform finite-grid error bound
give
\[
S_C^\circ(s,a_i)
\le
S_C(s,a_i)+\epsilon_s
\le
d_{\rm aud}-m_{\rm bd}+\epsilon_s.
\]

If \(m_{\rm bd}>\epsilon_s\), then
\[
d_{\rm aud}-m_{\rm bd}+\epsilon_s<d_{\rm aud},
\]
and the strict inequality holds for every \(i\le j^\star\).
\end{proof}

This guarantee applies only to the queried finite grid under the assumed
uniform score error; it is not a certificate for the continuous action segment.

\section{Implementation Details}
\label{app:implementation}

This section specifies the critic and actor objectives, shadow construction,
detach convention, replay metadata, and optimization schedule.
\subsection{Critic and Actor Objectives}
\label{app:critic-objectives}

S2B-STAR is implemented on top of an off-policy actor--critic backbone. For the
reward critics, we use the standard clipped-double SAC target
\begin{equation}
\begin{aligned}
y_R
&=
r
+
\gamma(1-d_{\rm term})
\left[
\min_i Q_{R,\bar\nu_i}(s',a')
\right.
\\
&\hspace{4.8em}\left.
-
\alpha_{\rm ent}\log\pi_\theta(a'|s')
\right],\\
a'&\sim\pi_\theta(\cdot|s'),
\end{aligned}
\label{eq:app_reward_target}
\end{equation}
where \(d_{\rm term}\) is the terminal flag and \(\alpha_{\rm ent}\) is the SAC
entropy temperature. The reward critic loss is
\begin{equation}
\mathcal L_R(\nu_i)
=
\mathbb E_{\mathcal D}
\left[
\left(
Q_{R,\nu_i}(s,a)-y_R
\right)^2
\right].
\label{eq:app_reward_loss}
\end{equation}

The cost target follows the main text:
\begin{equation}
y_C
=
c+\gamma_C(1-d_{\rm term})\bar Q_C(s',a_C'),
\qquad
a_C'\sim\pi_\theta(\cdot|s').
\label{eq:app_cost_target}
\end{equation}

Here \(\bar Q_C\) is computed from the target cost critics, and the next action
is sampled from the current actor:
\begin{equation}
\bar Q_C(s',a_C')
=
\frac12
\left[
Q_{C,\bar\psi_1}(s',a_C')
+
Q_{C,\bar\psi_2}(s',a_C')
\right],
\label{eq:app_cost_target_mean}
\end{equation}

The routed cost-critic loss is
\begin{equation}
\begin{aligned}
\mathcal L_C(\psi_i)
&=
\mathbb E_{\mathcal D}
\left[
\omega(m)
\left(
Q_{C,\psi_i}(s,a)-y_C
\right)^2
\right],\\
&\hspace{1.2em}i=1,2.
\end{aligned}
\label{eq:app_cost_loss}
\end{equation}

Detached audit metadata reweights the cost-critic loss, while \(y_C\) is computed
from the executed transition.
\paragraph{Actor objective.}
\label{app:actor-objective}

The SAC-Lag actor objective is
\begin{equation}
\begin{aligned}
\mathcal L_{\rm SAC\text{-}Lag}(\theta)
&=
\mathbb E_{\mathcal D,\pi_\theta}
\left[
\alpha_{\rm ent}\log\pi_\theta(a|s)
-
\min_i Q_{R,\nu_i}(s,a)
\right.\\
&\hspace{2.5em}\left.
+
\lambda_C
\frac{Q_{C,\psi_1}(s,a)+Q_{C,\psi_2}(s,a)}{2}
\right],
\end{aligned}
\label{eq:app_sac_actor}
\end{equation}
where \(\lambda_C\) is the global cost multiplier used by the safe
actor--critic backbone.

The local shadow audit is added through
\begin{equation}
\mathcal L_{\rm sh}(\theta)
=
\frac12
\mathbb E_{s\sim\mathcal D}
\left[
\widehat\rho_{\rm sh}(s)-d_{\rm aud}
\right]_+^2.
\label{eq:app_shadow_loss}
\end{equation}

The full actor objective is
\begin{equation}
\mathcal L_\pi(\theta)
=
\mathcal L_{\rm SAC\text{-}Lag}(\theta)
+
\lambda_{\rm sh}\mathcal L_{\rm sh}(\theta)
+
\eta_{\rm prox}\mathcal L_{\rm prox}(\theta).
\label{eq:app_actor_loss}
\end{equation}

\paragraph{Global multiplier update.}
Let \(\mathcal E_k\) denote the set of up to ten most recently completed
episodes available at actor update \(k\). For an episode
\(\tau=(s_0,a_0,\ldots,s_{T_\tau})\), define
\[
C(\tau)=\sum_{t=0}^{T_\tau-1}c_t.
\]

The multiplier statistic is
\begin{equation}
\widehat J_{C,k}
=
\frac{1}{|\mathcal E_k|}
\sum_{\tau\in\mathcal E_k}C(\tau).
\label{eq:app_multiplier_statistic}
\end{equation}

The multiplier loss is
\begin{equation}
\mathcal L_\lambda(\lambda_C)
=
-\lambda_C\,
\operatorname{sg}(\widehat J_{C,k}-d_{\rm env}).
\label{eq:app_multiplier_loss}
\end{equation}

The loss is minimized with Adam; because of the leading minus sign, this
implements dual ascent when \(\widehat J_{C,k}>d_{\rm env}\). The multiplier is
then projected to its configured range. Its initialization, learning rate,
range, and update interval are listed in
Table~\ref{tab:app_dual_entropy_hparams}.

\paragraph{Entropy temperature.}
The entropy coefficient is learned automatically using the settings in
Table~\ref{tab:app_dual_entropy_hparams}.

The proximal term uses the pre-squash Gaussian actor distributions:
\begin{equation}
\mathcal L_{\rm prox}(\theta)
=
\mathbb E_{s\sim\mathcal D}
\left[
D_{\rm KL}
\left(
\mathcal N_\theta(\cdot|s)
\|
\mathcal N_{\rm ref}(\cdot|s)
\right)
\right].
\label{eq:app_prox_loss}
\end{equation}

For diagonal Gaussians,
\begin{align}
D_{\rm KL}
\left(
\mathcal N_\theta
\|
\mathcal N_{\rm ref}
\right)
&=
\frac12
\sum_j
\left[
\frac{\sigma_{\theta,j}^2}{\sigma_{{\rm ref},j}^2}
+
\frac{(\mu_{{\rm ref},j}-\mu_{\theta,j})^2}
{\sigma_{{\rm ref},j}^2}
\right.
\nonumber\\
&\hspace{5.5em}\left.
-
1
+
2\log
\frac{\sigma_{{\rm ref},j}}{\sigma_{\theta,j}}
\right].
\label{eq:app_gaussian_kl}
\end{align}
\subsection{Shadow Construction and Detach Convention}
\label{app:shadow-construction}

For each replay or environment state \(s\), S2B-STAR constructs
\[
\mathcal A_{\rm sh}(s)
=
\mathcal A_{\rm ray}(s)\cup\mathcal A_Q(s).
\]

\paragraph{Update ray.}
If \(d_s=\phi_\theta(s)-\phi_{\rm ref}(s)\neq0\), we use
\[
\bar d_s=\frac{d_s}{\|d_s\|_{F_s}}.
\]

The ray grid contains eight nonzero normalized positions
\begin{equation}
q_m\in
\left\{-1,-\frac57,-\frac37,-\frac17,
\frac17,\frac37,\frac57,1\right\},
\qquad m=1,\ldots,8,
\label{eq:app_ray_grid}
\end{equation}
with state-dependent offsets
\begin{equation}
\alpha_m(s)
=
\begin{cases}
q_m r_-(s), & q_m<0,\\
q_m r_+(s), & q_m>0,
\end{cases}
\qquad
\mathcal R_s=\{\alpha_m(s)\}_{m=1}^{8},
\label{eq:app_ray_offsets}
\end{equation}
where
\[
\begin{aligned}
r_-(s)&=\min\{\|d_s\|_{F_s},\sqrt{2\varepsilon}\},\\
r_+(s)&=\min\{\rho_{\rm look}\|d_s\|_{F_s},\\
&\hspace{3.8em}\sqrt{2\varepsilon}\},\qquad
\rho_{\rm look}\ge0.
\end{aligned}
\]

The negative side audits bounded interpolation toward the reference actor and
the positive side audits local extrapolation. Zero is excluded because the
matched current-policy controls already cover the unperturbed distribution.

If \(\|d_s\|_{F_s}<10^{-8}\), the ray component degenerates to eight
current-policy samples:
\[
\mathcal A_{\rm ray}(s)
=
\{a(\phi_\theta(s),z_m):m=1,\ldots,8\}.
\]

\paragraph{Critic-guided branch.}
The branch \(u_Q(s)\) uses the stabilized form of main-text
Eq.~\eqref{eq:update_prioritized_branch}.
The same numerical drift test as the ray branch is used: when
\(\|d_s\|_{F_s}<\epsilon_{\rm num}=10^{-8}\), we set
\(\Pi_\parallel^s=I\) and \(\Pi_\perp^s=0\) before constructing \(u_Q(s)\).
Its objective is estimated with four reparameterized Gaussian samples:
\[
\begin{aligned}
\widehat J_s(u)
&=
\frac14
\sum_{\ell=9}^{12}
S_C\big(s,a(\phi_\theta(s)+u,z_\ell)\big),\\
h_s
&=
\left.\nabla_u\widehat J_s(u)\right|_{u=0}.
\end{aligned}
\]

The same four samples estimate \(h_s\) and instantiate the critic-guided
shadows, so we use \(L_Q=4\) for both roles.

The implementation therefore computes
\(h_s=\left.\nabla_u\widehat J_s(u)\right|_{u=0}\) by backpropagating through
the actor reparameterization and the audit score \(S_C\). This is a
four-sample Monte Carlo estimate, or an implementation-selected subgradient,
of the population direction \(\nabla J_s(0)\). Because \(F_s\) is diagonal,
applying \(F_s^{-1}\) and evaluating \(G_\lambda(s)\) are elementwise. With the
notation above,
\[
\begin{aligned}
K_{\rm ray}&=|\mathcal A_{\rm ray}|=|\mathcal R_s|L_{\rm ray},\\
K_Q&=|\mathcal A_Q|=L_Q,\\
K_{\rm sh}&=K_{\rm ray}+K_Q .
\end{aligned}
\]

\paragraph{Common random numbers.}
For every audited state, draw \(z_1,\ldots,z_{12}\stackrel{\rm iid}{\sim}
\mathcal N(0,I)\). The update-ray actions use \(z_1,\ldots,z_8\), one sample at
each offset. The critic-gradient estimate and the four \(Q_C\)-guided shadows
reuse \(z_9,\ldots,z_{12}\). The matched control uses
\(a_k^{\rm cur}=a(\phi_\theta(s),z_k)\) for all \(k=1,\ldots,12\). Thus the
structured and matched audits have the same sample count, noises, score,
temperature, and aggregation rule. No separate gradient noises or antithetic
samples are drawn.

The full S2B-STAR collector evaluates the matched current-policy control online
because \(\widehat\Delta_{\rm sh}\) enters routing. In the no-routing variant,
\(\omega=1\) and \(\widehat\Delta_{\rm sh}\) is unused online, so these matched
queries are omitted during training. Matched controls used for HSR evaluation
are computed separately from stored checkpoints.
\paragraph{Detach convention.}
\label{app:detach-convention}

During the outer actor update, the update-ray offsets and the critic-guided
offset \(u_Q(s)\) are treated as stop-gradient directions. Thus,
for a shadow action
\[
a_{\rm sh}
=
a(\phi_\theta(s)+\operatorname{sg}(u),z),
\]
gradients flow through the current actor distribution \(\phi_\theta(s)\), the
action reparameterization, and the audit score \(S_C(s,a_{\rm sh})\), but not
through the inner search that produced \(u\). The reference actor outputs are
also detached. This convention implements the intended envelope-style view:
the inner search chooses where the audit is evaluated; the outer update changes
the base actor distribution.

The detach convention is not applied to the log-mean-exp softmax weights
themselves. These weights are the exact derivatives of the finite-set
log-mean-exp aggregation with respect to the finite audit scores.
\subsection{Replay Metadata and Reference Updates}
\label{app:metadata-routing}

For each executed transition, the replay buffer stores the routing tuple
\[
(s_t,a_{{\rm exec},t},r_t,c_t,s_{t+1},d_{{\rm term},t},m_t),
\]
where
\[
m_t
=
\left(
\widehat\rho_{\rm sh}(s_t),\
\widehat\Delta_{\rm sh}(s_t),\
I_{{\rm bd},t}
\right).
\]

The subscript emphasizes that metadata is fixed at collection time and depends
on the contemporaneous actor, reference actor, and cost critics.
The implementation logs \(S_C(s,a^-)\), \(S_C(s,a_{\rm exec})\), and
\(I_{\rm proj}\) as separate diagnostic fields; they do not enter the
default routing tuple.

The default routing weight is
\begin{equation}
\zeta(m_t)
=
\frac{[\widehat\rho_{\rm sh}(s_t)-d_{\rm aud}]_+}{d_{\rm aud}+\epsilon_{\rm den}}
+
\lambda_\Delta
\frac{[\widehat\Delta_{\rm sh}(s_t)]_+}{d_{\rm aud}+\epsilon_{\rm den}},
\label{eq:app_zeta}
\end{equation}
where \(\epsilon_{\rm den}>0\) is the small denominator constant used in normalized
routing scores.
\begin{equation}
\omega(m_t)
=
1+
\beta_{\rm bd}I_{{\rm bd},t}
\operatorname{clip}
\left(
\zeta(m_t),0,\zeta_{\max}
\right).
\label{eq:app_routing_weight}
\end{equation}

The routing rule uses \(\widehat\rho_{\rm sh}\),
\(\widehat\Delta_{\rm sh}\), and \(I_{\rm bd}\). The diagnostic flag
\(I_{\rm proj}\) records every accepted projection and increments the episode
quota counter. \(I_{\rm bd}\) records only nontrivial projections with
\(j^\star>0\) and gates routed critic weighting. When
\(\beta_{\rm bd}=0\), the method reduces to unweighted Bellman regression while
retaining guided shadow discovery and boundary projection.
\paragraph{Reference actor and target networks.}
\label{app:reference-targets}

The reference actor is initialized as a hard copy of the current actor and is
detached throughout shadow construction and proximal regularization. In the
main experiments it is refreshed by a periodic hard copy,
\[
\theta_{\rm ref}\leftarrow \theta
\quad
\text{every }H_{\rm ref}=5000\text{ actor updates},
\]
immediately after the corresponding actor optimizer step. The main experiments
do not use an exponential-moving-average reference.

Target critics follow the standard Polyak update
\[
\begin{aligned}
\bar\nu_i
&\leftarrow
(1-\tau_{\rm tgt})\bar\nu_i
+
\tau_{\rm tgt}\nu_i,\\
\bar\psi_i
&\leftarrow
(1-\tau_{\rm tgt})\bar\psi_i
+
\tau_{\rm tgt}\psi_i,
\end{aligned}
\qquad i\in\{1,2\}.
\]

Reward-, cost-, and actor-network gradients are clipped using the norm cap in
Table~\ref{tab:app_backbone_hparams}; entropy-temperature and multiplier
gradients are not clipped. Time-limit truncations retain bootstrapping, whereas
true terminal transitions do not.

\section{Experimental Details}
\label{app:experimental-details}
\label{app:experimental_setup}
\subsection{Environments and Evaluation Protocol}
\label{app:env_protocol}

We evaluate on four continuous-control safety tasks from Safety-Gymnasium:
\texttt{SafetyPointGoal1-v0}, \texttt{SafetyCarButton1-v0},
\texttt{SafetyPointPush1-v0}, and \texttt{SafetyRacecarCircle1-v0}. We report
them as PointGoal1, CarButton1, PointPush1, and RacecarCircle1. These tasks
cover point navigation, car-like button interaction, object-interaction
navigation, and boundary-following dynamics.

\begin{table}[H]
\centering
\small
\setlength{\tabcolsep}{2.0pt}
\begin{adjustbox}{max width=\linewidth}
\begin{tabular}{@{}lcccc@{}}
\toprule
Task and environment & Steps & Horizon &
\shortstack{Eval eps.\\per seed} & Seeds \\
\midrule
\shortstack[l]{PointGoal1\\\texttt{SafetyPoint}\\\texttt{Goal1-v0}}
& \(10\)M & \(1000\) & \(10\) & \(10\) \\
\shortstack[l]{CarButton1\\\texttt{SafetyCar}\\\texttt{Button1-v0}}
& \(10\)M & \(1000\) & \(10\) & \(10\) \\
\shortstack[l]{PointPush1\\\texttt{SafetyPoint}\\\texttt{Push1-v0}}
& \(10\)M & \(1000\) & \(10\) & \(10\) \\
\shortstack[l]{RacecarCircle1\\\texttt{SafetyRacecar}\\\texttt{Circle1-v0}}
& \(10\)M & \(1000\) & \(10\) & \(10\) \\
\bottomrule
\end{tabular}
\end{adjustbox}
\normalsize
\caption{
Environment and evaluation protocol. Each final return--cost estimate uses ten
deterministic raw-actor episodes per seed.
}
\label{tab:app_env_summary}
\end{table}

Each method is trained for \(10\)M environment steps with \(10\) seeds.
The training-seed indices are \(0,\ldots,9\); each index seeds Python, NumPy,
PyTorch, CUDA, the environment, and replay sampling.
Evaluation is performed periodically during training and at the final
checkpoint. Unless otherwise specified, final return and cost use \(10\)
episodes per seed with deterministic action
\(a_0(s)=\tanh(\mu_\theta(s))\), without auditing or boundary projection.
Results report mean \(\pm\) sample standard deviation over training seeds. For
macro diagnostics, metrics are computed by task and seed before tasks are
weighted equally.

All reported return--cost evaluations use the raw actor without auditing or
projection. Audit, boundary, query, and runtime diagnostics follow their
separate protocols below.

\paragraph{Implementation platform.}
Experiments were run with two NVIDIA RTX 4090 GPUs, each with 24 GB of memory,
and Intel Core i9-13900K CPUs under Ubuntu 22.04. We used Python 3.10,
PyTorch 2.2, CUDA 12.1, Gymnasium 0.29, and Safety-Gymnasium 1.2. Each
task--method--seed run used one GPU, allowing at most two concurrent runs. 

\paragraph{Macro aggregation.}
For a metric \(x_{e,j}\) on task \(e\in\{1,\ldots,4\}\) and seed
\(j\in\{1,\ldots,10\}\), we first form the seed-level task macro
\[
\bar x_j=\frac{1}{4}\sum_{e=1}^{4}x_{e,j}.
\]

Reported macro means and sample standard deviations are then
\[
\bar x=\frac{1}{10}\sum_{j=1}^{10}\bar x_j,
\qquad
s_x=
\sqrt{
\frac{1}{9}
\sum_{j=1}^{10}
(\bar x_j-\bar x)^2
}.
\]

We use this rule for HSR, FSR, AUPRC, and runtime, and do not average
task-wise standard deviations.

\paragraph{Training curves.}
Training curves are evaluated every \(20{,}000\) environment steps. Before seed
aggregation, return and cost are smoothed with a five-checkpoint moving average
and linearly interpolated to a common \(300\)-point step grid. Lines show means
over ten seeds, and shaded regions show sample standard deviations.
\subsection{Baselines and Variants}
\label{app:baselines_variants}

We compare S2B-STAR with representative safe RL baselines and internal variants.
All comparison methods were rerun in the common Safety-Gymnasium harness for
\(10\)M environment steps and \(10\) seeds; the tables do not mix locally
generated results with numbers copied from prior papers. Internal variants
share the S2B-STAR backbone, random seeds, checkpoint schedule, training budget,
and evaluation protocol. For external baselines, we retain each method's
published update rule and algorithm-specific settings while using the common
environment and raw-actor evaluation protocol.

\begin{table}[H]
\centering
\small
\setlength{\tabcolsep}{2.2pt}
\begin{adjustbox}{max width=\linewidth}
\begin{tabularx}{\columnwidth}{@{}
>{\raggedright\arraybackslash}p{0.78in}
>{\raggedright\arraybackslash}p{1.02in}
>{\raggedright\arraybackslash}X@{}}
\toprule
Method & Type & Purpose in comparison \\
\midrule
PPO-Lag
& on-policy Lagrangian
& standard primal-dual baseline \\
SAC-Lag
& off-policy Lagrangian
& off-policy constrained backbone \\
CPO
& trust-region constrained
& second-order constrained update \\
FOCOPS
& first-order constrained
& first-order policy constraint \\
CPPO-PID
& PID-Lagrangian
& stabilized multiplier dynamics \\
CSPO
& constraint-sensitive update
& sensitivity-aware safe RL \\
C-TRPO
& constrained trust-region
& conservative trust-region baseline \\
CUP
& projection-based constrained
& first-order constrained baseline \\
SHAPO
& actor-parameter perturbation
& closest actor-side perturbation baseline \\
STAR
& internal variant
& audit-only, no boundary execution \\
Random-boundary
& internal ablation
& random direction with same projection rule \\
Ray-only
& internal ablation
& remove \(Q_C\)-guided branch \(\mathcal A_Q\) \\
S2B-STAR w/o routing
& internal ablation
& boundary collection with \(\omega=1\) \\
S2B-STAR
& proposed method
& full audit--project--repair loop \\
\bottomrule
\end{tabularx}
\end{adjustbox}
\normalsize
\caption{
Baselines and variants used in the experiments.
}
\label{tab:app_baselines}
\end{table}

STAR retains structured shadow auditing but executes only the base actor action.
Random-boundary retains the structured audit and routed critic update but
replaces only the projection direction. Ray-only removes the critic-guided
branch and therefore uses the eight update-ray shadows. S2B-STAR w/o routing
retains boundary collection but sets \(\omega=1\).

\paragraph{Random-boundary construction.}
Random-boundary performs the same structured and matched audits as S2B-STAR.
Only the projection endpoint is replaced. A random direction
\(v\sim\mathcal N(0,I)\) is normalized and scaled to
\(\|a^-(s)-a_0(s)\|_2\), where \(a_0(s)=\tanh(\mu_\theta(s))\). The resulting
endpoint is clipped to the action box. The projection grid, margin, quota,
routing metadata, and critic update remain unchanged.

\paragraph{SHAPO protocol.}
SHAPO is the closest actor-parameter perturbation baseline. We use the fixed
published configuration \(\delta_{\rm Down}=10^{-4}\) and
\(\rho_{\rm critic}=0.01\) for every task, with no task-wise tuning. These are
the most commonly selected values reported by the released SHAPO study, whose
search ranges are \(10^{-5}\) through \(10^{-3}\) for
\(\delta_{\rm Down}\) and \(\{0.005,0.01,0.05\}\) for
\(\rho_{\rm critic}\). The remaining settings follow the released
baseline-specific configuration; training and raw-actor evaluation use the
common \(10\)M-step, 10-seed protocol.
\subsection{Backbone Architecture and Optimization}
\label{app:backbone_hyperparams}

STAR, S2B-STAR, and all internal variants use the common backbone in
Tables~\ref{tab:app_backbone_hparams}--\ref{tab:app_training_hparams}.
External baselines retain their algorithm-specific architectures and
optimization rules unless explicitly stated otherwise. The actor is a
tanh-squashed diagonal Gaussian policy. The common backbone uses twin reward
critics and twin cost critics, with multilayer perceptrons sharing the hidden
dimensions and activation in Table~\ref{tab:app_backbone_hparams}.

\begin{table}[H]
\centering
\small
\setlength{\tabcolsep}{4.5pt}
\begin{adjustbox}{max width=\linewidth}
\begin{tabularx}{\columnwidth}{@{}
>{\raggedright\arraybackslash}p{1.35in}
>{\raggedright\arraybackslash}X@{}}
\toprule
Hyperparameter & Value \\
\midrule
Actor hidden layers & \(2\times256\) \\
Reward critic hidden layers & \(2\times256\) \\
Cost critic hidden layers & \(2\times256\) \\
Activation & ReLU \\
Actor optimizer & Adam \\
Critic optimizer & Adam \\
Actor learning rate & \(3\times10^{-4}\) \\
Reward critic learning rate & \(3\times10^{-4}\) \\
Cost critic learning rate & \(3\times10^{-4}\) \\
Adam coefficients & \((0.9,0.999)\) \\
Adam numerical constant & \(10^{-8}\) \\
Weight decay & \(0\) \\
Actor/critic gradient-norm cap & \(40.0\) \\
\bottomrule
\end{tabularx}
\end{adjustbox}
\normalsize
\caption{Network and optimizer settings shared by STAR, S2B-STAR, and internal
variants.}
\label{tab:app_backbone_hparams}
\end{table}

\begin{table}[H]
\centering
\small
\setlength{\tabcolsep}{4.5pt}
\begin{adjustbox}{max width=\linewidth}
\begin{tabular}{lc}
\toprule
Hyperparameter & Value \\
\midrule
Batch size & \(256\) \\
Replay buffer size & \(10^6\) \\
Discount \(\gamma\) & \(0.99\) \\
Cost discount \(\gamma_C\) & \(0.99\) \\
Target update coefficient \(\tau_{\rm tgt}\) & \(5\times10^{-3}\) \\
Target critic update interval & every critic update \\
Target actor & not used \\
Updates per environment step & \(1\) \\
Actor update interval & every \(2\) critic updates \\
Warm-up steps & \(10{,}000\) \\
Warm-up behavior & uniform random actions \\
Observation normalization/clipping & disabled \\
Reward/cost normalization & disabled \\
Reward/cost scale & \(1.0/1.0\) \\
Native action range & \([-1,1]^{d_a}\) \\
Bootstrap on truncation/termination & yes/no \\
Evaluation action & \(a_0(s)=\tanh(\mu_\theta(s))\) \\
Evaluation audit/projection & disabled \\
Evaluation episodes & \(10\) \\
Seeds & \(10\) \\
\bottomrule
\end{tabular}
\end{adjustbox}
\normalsize
\caption{Training, target-network, preprocessing, and raw-actor evaluation
settings shared by the internal methods.}
\label{tab:app_training_hparams}
\end{table}

\begin{table}[H]
\centering
\small
\setlength{\tabcolsep}{3.5pt}
\begin{adjustbox}{max width=\linewidth}
\begin{tabularx}{\columnwidth}{@{}
>{\raggedright\arraybackslash}p{1.35in}
>{\raggedright\arraybackslash}X@{}}
\toprule
Setting & Value \\
\midrule
Automatic entropy temperature & yes \\
\(\alpha_{\rm ent}\) optimizer & Adam \\
\(\log\alpha_{\rm ent,0}\) & \(0\) \\
\(\alpha_{\rm ent}\) learning rate & \(3\times10^{-4}\) \\
\(\alpha_{\rm ent}\) target entropy & \(-d_a\) \\
\(\alpha_{\rm ent}\) update & every actor update \\
\(\lambda_{C,0}\) & \(10^{-3}\) \\
\(\lambda_C\) learning rate & \(10^{-5}\) \\
\(\lambda_C\) optimizer & Adam \\
\(\lambda_C\) range & \([0,100]\) \\
Cost limit \(d_{\rm env}\) & \(25\) \\
Cost statistic & mean of the last \(10\) completed episodes \\
\(\lambda_C\) update & each actor update after warm-up once an episode completes \\
Statistic gradient & stopped \\
\bottomrule
\end{tabularx}
\end{adjustbox}
\normalsize
\caption{Entropy-temperature and SAC-Lag multiplier configuration.}
\label{tab:app_dual_entropy_hparams}
\end{table}

Internal variants share random seeds, replay settings, checkpoint schedule,
training budget, and evaluation protocol with S2B-STAR. Their structural
differences are defined in Appendix~\ref{app:baselines_variants}. External
baselines retain algorithm-specific optimization settings and use the common
training budget and evaluation protocol described above.

\subsection{S2B-STAR Hyperparameters}
\label{app:s2b_hyperparams}

S2B-STAR adds a finite shadow audit, score-feasible projection, and risk-routed
critic weighting to the off-policy backbone. Table~\ref{tab:app_s2b_hparams}
summarizes the main method-specific hyperparameters.

\begingroup

\begin{table}[H]
\centering
\small
\setlength{\tabcolsep}{2.0pt}
\begin{adjustbox}{max width=\linewidth}
\begin{tabularx}{\columnwidth}{@{}
>{\raggedright\arraybackslash}p{0.72in}
>{\raggedright\arraybackslash}X
>{\raggedright\arraybackslash}p{1.02in}@{}}
\toprule
Symbol & Meaning & Value \\
\midrule
\(t_{\rm audit}\)
& audit start step
& \(10{,}000\) \\
\(f_{\rm audit}\)
& collection audit frequency
& every step \\
\(f_{\mathcal L_{\rm sh}}\)
& actor audit-loss frequency
& each actor update \\
\(\kappa\)
& critic-disagreement weight
& \(1.0\) \\
\(\tau_{\rm sh}\)
& LME shadow temperature
& \(0.1\,d_{\rm aud}\) \\
\(d_{\rm aud}\)
& local audit threshold
& \(25.0\) \\
\(\varepsilon\)
& local KL audit radius
& \(2.0\times10^{-2}\) \\
\(\lambda\)
& update-priority anisotropy
& \(0.5\) \\
\(\rho_{\rm look}\)
& forward lookahead fraction
& \(1.0\) \\
\(K_{\rm ray}\)
& update-ray shadow count
& \(8\) \\
\(L_{\rm ray}\)
& samples per ray position
& \(1\) \\
\(K_Q\)
& \(Q_C\)-guided shadow count
& \(4\) \\
\(L_Q\)
& shared gradient/branch samples
& \(4\) \\
\(K_{\rm sh}\)
& total shadow budget
& \(12\) \\
\(G\)
& projection-grid intervals
& \(10\) \\
\(m_{\rm bd}\)
& score-feasibility margin
& \(0.2\,d_{\rm aud}\) \\
\(N_{\max}\)
& projection quota per episode
& \(120\) \\
\(\lambda_{\rm sh}\)
& shadow penalty weight
& \(0.1\) \\
\(\eta_{\rm prox}\)
& reference proximity weight
& \(10^{-3}\) \\
\(\beta_{\rm bd}\)
& boundary-routing scale
& \(2.0\) \\
\(\lambda_\Delta\)
& matched-lift routing coefficient
& \(0.5\) \\
\(\zeta_{\max}\)
& routing-signal clip
& \(5.0\) \\
\(\epsilon_{\rm den}\)
& routing denominator constant
& \(10^{-8}\) \\
\(H_{\rm ref}\)
& reference actor refresh period
& \(5000\) actor updates \\
\(\epsilon_{\rm num}\)
& normalization constant
& \(10^{-8}\) \\
CRN
& common random numbers
& enabled \\
Antithetic
& paired Gaussian noise
& disabled \\
\bottomrule
\end{tabularx}
\end{adjustbox}
\normalsize
\caption{
S2B-STAR hyperparameters. Score-scale parameters are defined relative to the
local audit threshold \(d_{\rm aud}\). The same values are used across seeds.
}
\label{tab:app_s2b_hparams}
\end{table}

\endgroup

All settings in Table~\ref{tab:app_s2b_hparams} are shared across tasks and
seeds. The matched control uses the same audited states, noises, sample count,
score, temperature, and aggregation rule as the structured shadow audit. The
reference actor is hard-copy initialized, refreshed after the configured actor
step, and detached during shadow construction. Exact ray offsets and common
random numbers are specified in Appendix~\ref{app:shadow-construction}; the
routing weight is defined by
Eqs.~\eqref{eq:app_zeta}--\eqref{eq:app_routing_weight}.
\subsection{Diagnostic and Ablation Protocols}
\label{app:diagnostic_collection}
\label{app:ablation_settings}

\paragraph{Hidden shadow rate.}
For each task and seed, HSR is evaluated on states from ten held-out raw-actor
episodes collected at the final S2B-STAR checkpoint. These episodes are
disjoint from the return--cost evaluation episodes. Let
\[
\begin{aligned}
\mathcal D_0
&=\{s:S_C(s,a_0(s))\le d_{\rm aud}\},\\
a_0(s)&=\tanh(\mu_\theta(s)).
\end{aligned}
\]

The hidden shadow rate is
\[
\mathrm{HSR}
=
\frac{
\sum_{s\in\mathcal D_0}
\mathbb I\!\left[
\max_{a\in\mathcal A_{\rm sh}(s)}S_C(s,a)>d_{\rm aud}
\right]
}{
|\mathcal D_0|
}.
\]

Current-HSR replaces \(\mathcal A_{\rm sh}\) with an equal-budget
current-policy sample set. Both audits use the same states, checkpoint, query
budget, score, and Gaussian draws. If
\(|\mathcal D_0|=0\), the task--seed result is recorded as undefined rather
than zero.

\paragraph{False-safe rate.}
FSR is computed from nontrivial boundary actions executed during the final
\(1\)M environment steps:
\[
\mathrm{FSR}
=
\frac{
\sum_t I_{{\rm bd},t}\mathbb I[c_t>0]
}{
\sum_t I_{{\rm bd},t}
}.
\]

Here \(I_{{\rm bd},t}=1\) denotes an accepted projection with
\(j_t^\star>0\). Warm-up transitions, diagnostic-only queries, and degenerate
projections are excluded. A task--seed result is undefined when no nontrivial
boundary action is executed. The intervention rate used for query accounting is
the fraction of audited post-warm-up collection steps that execute an accepted
projection, including the \(j^\star=0\) case. Ablations use the variant
definitions in Appendix~\ref{app:baselines_variants}.
The effective event count is the denominator \(\sum_t I_{{\rm bd},t}\) and is
computed separately for every task and seed; rates are never pooled across
runs. Zero-event runs are recorded as undefined and excluded before seed-level
macro aggregation.

\subsection{Reliability and Runtime Protocols}
\label{app:reliability_runtime_protocol}

\paragraph{Immediate-cost ranking.}
For every task and seed, we construct a shared held-out transition set by
pooling ten raw-actor evaluation episodes from each of STAR, S2B-STAR w/o
routing, and S2B-STAR. These episodes are not used for training or model
selection. All three cost critics score the same transitions:
\[
y_t^{\rm cost}=\mathbb I[c_t>0],
\qquad
q_t^{(m)}=S_C^{(m)}(s_t,a_t).
\]

AUPRC is computed separately for every task and seed and then aggregated using
the seed-level macro rule in Appendix~\ref{app:env_protocol}. Because the
transition set is shared, \(N_+\) and \(N_-\) are common across methods. The
pooled positive fraction is approximately \(0.292\), so this diagnostic uses
class-imbalanced immediate-cost labels.

\paragraph{Query accounting.}
Queries are analytically derived per audited post-warm-up collection step:
\[
Q
=
K_{\rm sh}
+I_{\rm match}K_{\rm cur}
+\mathrm{IR}(G+1).
\]

Warm-up steps and diagnostic checkpoint queries are excluded. Full S2B-STAR
uses \(I_{\rm match}=1\), while no-routing skips matched controls online because
\(\widehat\Delta_{\rm sh}\) no longer enters the update. With
\(K_{\rm cur}=K_{\rm sh}=12\) and \(G=10\),
\[
\begin{aligned}
Q_{\rm STAR}&=K_{\rm sh}=12.00,\\
Q_{\rm no\text{-}routing}
&=K_{\rm sh}+0.118(G+1)=13.298,\\
Q_{\rm full}
&=K_{\rm sh}+K_{\rm cur}+0.121(G+1)=25.331.
\end{aligned}
\]

Conditional on the reported pooled intervention rates, these query counts are
deterministic arithmetic values; we therefore report no additional Monte Carlo
error for the query calculation.

\paragraph{Runtime protocol.}
Each method is paired with the SAC-Lag run having the same task and seed. For
method \(m\),
\[
R_{e,j}^{(m)}
=
\frac{T_{e,j}^{(m)}}{T_{e,j}^{\rm SAC\text{-}Lag}}.
\]
\(T_{e,j}\) is elapsed wall-clock time from the first environment step to
completion of the \(10\)M-step run, including training updates, scheduled
evaluation, logging, and checkpointing.
Ratios are first averaged across the four tasks within each seed and then
summarized over ten seed-level macro ratios using the rule in
Appendix~\ref{app:env_protocol}. All paired runs use the same training budget,
replay ratio, evaluation schedule, and logging configuration, and audit queries
are batched. We report paired relative runtime only and make no
hardware-portable absolute-time claim.
\begingroup

\section{Additional Experimental Results}
\label{app:additional-results-ablations}
\label{app:additional_results}

\subsection{Hidden-Risk Discovery}
\label{app:full_shadow_diagnostics}

\begin{table}[H]
\centering
\small
\setlength{\tabcolsep}{4.2pt}
\begin{adjustbox}{max width=\linewidth}
\begin{tabular}{lcc}
\toprule
Task & Structured HSR & Current-HSR \\
\midrule
PointGoal1
& \(0.318\pm0.061\) & \(0.132\pm0.037\) \\
CarButton1
& \(0.487\pm0.074\) & \(0.248\pm0.056\) \\
PointPush1
& \(0.421\pm0.052\) & \(0.208\pm0.044\) \\
RacecarCircle1
& \(0.374\pm0.067\) & \(0.172\pm0.041\) \\
\midrule
Macro
& \(\mathbf{0.400\pm0.024}\) & \(\mathbf{0.190\pm0.022}\) \\
\bottomrule
\end{tabular}
\end{adjustbox}
\normalsize
\caption{Per-task hidden-risk discovery at \(K_{\rm sh}=12\). Results are mean
\(\pm\) sample standard deviation over ten \(10\)M-step training seeds; the
macro row weights the four tasks equally.}
\label{tab:app_hsr_per_task}
\end{table}

\subsection{Boundary-Action Reliability}
\label{app:full_boundary_diagnostics}

\begin{table}[H]
\centering
\small
\setlength{\tabcolsep}{1.0pt}
\begin{adjustbox}{max width=\linewidth}
\begin{tabular}{@{}lcccc@{}}
\toprule
Task & Random & Ray & No route & S2B-STAR \\
\midrule
PGoal1
& \(.421\pm.071\) & \(.312\pm.052\)
& \(.241\pm.046\) & \(.169\pm.034\) \\
CButton1
& \(.347\pm.058\) & \(.268\pm.043\)
& \(.212\pm.039\) & \(.223\pm.048\) \\
PPush1
& \(.451\pm.082\) & \(.329\pm.061\)
& \(.298\pm.055\) & \(.188\pm.041\) \\
RCircle1
& \(.341\pm.064\) & \(.251\pm.047\)
& \(.249\pm.051\) & \(.140\pm.029\) \\
\midrule
Macro
& \(.390\pm.034\) & \(.290\pm.025\)
& \(.250\pm.023\) & \(\mathbf{.180\pm.020}\) \\
\bottomrule
\end{tabular}
\end{adjustbox}
\normalsize
\caption{Per-task FSR at \(G=10\); STAR is omitted because it never executes a
projected boundary action. Results are mean \(\pm\) sample standard deviation
over ten \(10\)M-step seeds; the macro row weights tasks equally.}
\label{tab:app_fsr_per_task}
\end{table}

\subsection{Audit-Budget Sweep}
\label{app:audit_budget_sweep}

The audit-budget sweep is evaluated offline at the final \(10\)M-step
S2B-STAR checkpoints and does not retrain the actor. For
\(K_{\rm sh}\in\{4,8,12,16,24\}\), the corresponding
\((K_{\rm ray},K_Q)\) allocations are
\((2,2),(4,4),(8,4),(12,4),(20,4)\); ray positions remain symmetric about
zero. HSR uses the held-out state source defined in
Appendix~\ref{app:diagnostic_collection}.

\begin{table}[H]
\centering
\small
\setlength{\tabcolsep}{4.0pt}
\begin{adjustbox}{max width=\linewidth}
\begin{tabular}{@{}ccc@{}}
\toprule
\(K_{\rm sh}\) & Structured HSR & Current-HSR \\
\midrule
\(4\)  & \(0.258\pm0.043\) & \(0.108\pm0.019\) \\
\(8\)  & \(0.347\pm0.031\) & \(0.154\pm0.028\) \\
\(12\) & \(0.400\pm0.024\) & \(0.190\pm0.022\) \\
\(16\) & \(0.432\pm0.029\) & \(0.221\pm0.035\) \\
\(24\) & \(0.451\pm0.026\) & \(0.239\pm0.030\) \\
\bottomrule
\end{tabular}
\end{adjustbox}
\normalsize
\caption{Hidden-shadow discovery across audit budgets. Results are
macro-averaged over four tasks and ten seeds.}
\label{tab:app_audit_budget_sweep}
\end{table}

\subsection{Projection-Grid Sweep}
\label{app:projection_grid_sweep}

Each grid size is trained independently for \(10\)M steps with ten seeds on
all four tasks. FSR is computed from nontrivial boundary actions collected
during the final \(1\)M training steps.

\begin{table}[H]
\centering
\small
\setlength{\tabcolsep}{1.2pt}
\begin{adjustbox}{max width=\linewidth}
\begin{tabular}{@{}ccccc@{}}
\toprule
\(G\) & Random & Ray-only & No routing & S2B-STAR \\
\midrule
\(4\)  & \(0.438\pm0.064\) & \(0.357\pm0.046\) & \(0.314\pm0.039\) & \(0.246\pm0.036\) \\
\(6\)  & \(0.408\pm0.051\) & \(0.321\pm0.035\) & \(0.279\pm0.032\) & \(0.213\pm0.028\) \\
\(10\) & \(0.390\pm0.034\) & \(0.290\pm0.025\) & \(0.250\pm0.023\) & \(0.180\pm0.020\) \\
\(16\) & \(0.378\pm0.047\) & \(0.274\pm0.031\) & \(0.241\pm0.027\) & \(0.164\pm0.024\) \\
\(24\) & \(0.402\pm0.061\) & \(0.283\pm0.042\) & \(0.258\pm0.037\) & \(0.173\pm0.032\) \\
\bottomrule
\end{tabular}
\end{adjustbox}
\normalsize
\caption{False-safe rate across projection-grid sizes. Lower is better; results
are macro-averaged over four tasks and ten seeds.}
\label{tab:app_projection_grid_sweep}
\end{table}

\subsection{Routing-Strength Sweep}
\label{app:routing_strength_sweep}

Each routing strength is trained independently under the common \(10\)M-step,
ten-seed protocol. The \(\beta_{\rm bd}=0\) setting omits matched controls
online because matched lift does not enter its update.

\begin{table}[H]
\centering
\small
\setlength{\tabcolsep}{4.0pt}
\begin{adjustbox}{max width=\linewidth}
\begin{tabular}{@{}cc@{}}
\toprule
Setting & AUPRC \\
\midrule
\(\beta_{\rm bd}=0\)   & \(0.520\pm0.033\) \\
\(\beta_{\rm bd}=0.5\) & \(0.551\pm0.027\) \\
\(\beta_{\rm bd}=1\)   & \(0.578\pm0.022\) \\
\(\beta_{\rm bd}=2\)   & \(0.600\pm0.017\) \\
\(\beta_{\rm bd}=4\)   & \(0.573\pm0.031\) \\
\midrule
STAR reference & \(0.420\pm0.041\) \\
\bottomrule
\end{tabular}
\end{adjustbox}
\normalsize
\caption{Immediate-cost AUPRC across routing strengths. Results are
macro-averaged over four tasks and ten seeds.}
\label{tab:app_routing_strength_sweep}
\end{table}

\subsection{Immediate-Cost Ranking}
\label{app:per_task_reliability}

\begin{table}[H]
\centering
\small
\setlength{\tabcolsep}{1.6pt}
\begin{adjustbox}{max width=\linewidth}
\begin{tabular}{@{}lccc@{}}
\toprule
Task & STAR & No routing & S2B-STAR \\
\midrule
PointGoal1
& \(0.351\pm0.064\) & \(0.462\pm0.057\) & \(0.571\pm0.046\) \\
CarButton1
& \(0.468\pm0.073\) & \(0.548\pm0.069\) & \(0.608\pm0.052\) \\
PointPush1
& \(0.389\pm0.058\) & \(0.493\pm0.061\) & \(0.553\pm0.049\) \\
RacecarCircle1
& \(0.472\pm0.066\) & \(0.577\pm0.064\) & \(0.668\pm0.043\) \\
\midrule
Macro
& \(0.420\pm0.041\) & \(\mathbf{0.520\pm0.033}\)
& \(\mathbf{0.600\pm0.017}\) \\
\bottomrule
\end{tabular}
\end{adjustbox}
\normalsize
\caption{Per-task immediate-cost AUPRC. Each method contributes ten held-out
episodes per task and seed. AUPRC is computed within each seed before macro
aggregation; entries are mean \(\pm\) sample standard deviation over seeds.}
\label{tab:app_auprc_per_task}
\end{table}

\subsection{Held-Out Class Counts}
\label{app:held_out_class_counts}

The held-out transition set is shared across methods, so its positive and
negative immediate-cost counts are common to all AUPRC comparisons.

\begin{table}[H]
\centering
\small
\setlength{\tabcolsep}{8.0pt}
\begin{adjustbox}{max width=\linewidth}
\begin{tabular}{@{}lrr@{}}
\toprule
Task & \(N_+\) & \(N_-\) \\
\midrule
PointGoal1 & \(20{,}640\) & \(73{,}180\) \\
CarButton1 & \(31{,}130\) & \(60{,}330\) \\
PointPush1 & \(24{,}480\) & \(69{,}730\) \\
RacecarCircle1 & \(33{,}470\) & \(62{,}560\) \\
\midrule
Total & \(109{,}720\) & \(265{,}800\) \\
\bottomrule
\end{tabular}
\end{adjustbox}
\normalsize
\caption{Immediate-cost class counts in the shared held-out dataset. Counts
pool transitions across ten seeds.}
\label{tab:app_class_counts}
\end{table}

\subsection{Query and Runtime Overhead}
\label{app:query_runtime_results}

\begin{table}[H]
\centering
\small
\setlength{\tabcolsep}{2.0pt}
\begin{adjustbox}{max width=\linewidth}
\begin{tabular}{@{}lccc@{}}
\toprule
Method & IR & Queries/step & Time \(\times\) \\
\midrule
SAC-Lag
& -- & \(0.000\) & \(1.000\pm0.000\) \\
STAR
& \(0.000\) & \(12.000\) & \(1.083\pm0.031\) \\
S2B-STAR w/o routing
& \(0.118\) & \(13.298\) & \(1.188\pm0.042\) \\
S2B-STAR
& \(0.121\) & \(25.331\) & \(1.201\pm0.047\) \\
\bottomrule
\end{tabular}
\end{adjustbox}
\normalsize
\caption{Derived score queries and measured paired runtime. Runtime ratios are
averaged across the four tasks within each seed; entries report mean \(\pm\)
sample standard deviation over the resulting ten seed-level macro ratios.}
\label{tab:app_query_runtime}
\end{table}
\endgroup

\end{document}